\pdfoutput=1
\documentclass[10pt,twocolumn,letterpaper]{article}
\usepackage[pagenumbers]{cvpr}

\usepackage{cuted} %

\usepackage{currfile} %

\usepackage{caption} %

\usepackage{microtype}

\usepackage{colortbl}          %

\usepackage{tikz}
\usetikzlibrary{positioning,arrows.meta,fit,calc,backgrounds,decorations.pathreplacing,shapes.geometric}

\definecolor{bpOurs}{RGB}{0,114,178}      %
\definecolor{bpPrior}{RGB}{213,94,0}      %
\definecolor{bpData}{RGB}{0,158,115}      %
\definecolor{bpAccent}{RGB}{230,159,0}    %
\definecolor{bpGray}{RGB}{110,110,110}    %
\definecolor{bpLight}{RGB}{238,238,238}   %
\colorlet{bpOursFill}{bpOurs!18}
\colorlet{bpPriorFill}{bpPrior!15}
\colorlet{bpDataFill}{bpData!15}

\tikzset{
  bp/base/.style   ={draw=black!70, line width=0.5pt, rounded corners=2pt, align=center,
                     font=\sffamily\scriptsize, minimum height=0.6cm, inner sep=3pt},
  bp/module/.style ={bp/base, fill=white},
  bp/frozen/.style ={bp/base, fill=bpLight, draw=bpGray, text=black!80},
  bp/ours/.style   ={bp/base, fill=bpOursFill, draw=bpOurs, line width=0.7pt},
  bp/prior/.style  ={bp/base, fill=bpPriorFill, draw=bpPrior},
  bp/data/.style   ={bp/base, fill=bpDataFill, draw=bpData},
  bp/flow/.style   ={-{Latex[length=1.6mm]}, line width=0.6pt, black!75},
  bp/note/.style   ={font=\sffamily\tiny, text=bpGray, align=center},
  bp/panel/.style  ={font=\sffamily\footnotesize\bfseries, anchor=west},
  bp/frame/.style  ={draw=black!70, fill=white, line width=0.4pt},
}

\newcommand{\figfont}{\sffamily\fontsize{8}{9.6}\selectfont}
\definecolor{ovOurs}{HTML}{EB6834}\definecolor{ovOursF}{HTML}{FCE8DD}
\definecolor{ovGray}{HTML}{A9A7A0}\definecolor{ovGrayF}{HTML}{F1F0EC}\definecolor{ovInk}{HTML}{3A3935}
\definecolor{ovD1}{HTML}{DBE8F3}\definecolor{ovD2}{HTML}{A9C8E3}\definecolor{ovD3}{HTML}{6FA3CF}\definecolor{ovD4}{HTML}{3F7CB6}
\definecolor{ovPink}{HTML}{C0457A}
\definecolor{ovG0}{HTML}{F3F3F3}\definecolor{ovG1}{HTML}{D2D1D1}\definecolor{ovG2}{HTML}{B0B0AE}
\definecolor{ovG3}{HTML}{8F8E8C}\definecolor{ovG4}{HTML}{6D6C6A}\definecolor{ovG5}{HTML}{585753}
\tikzset{ovfig/.style={x=1cm, y=1cm, font=\figfont, text=black,
  frozen/.style={draw=ovGray, fill=ovGrayF, line width=0.5pt, rounded corners=2pt, align=center, minimum height=0.86cm},
  ours/.style={draw=ovOurs, fill=ovOursF, line width=0.6pt, rounded corners=2pt, align=center, minimum height=0.86cm},
  flow/.style={-{Latex[length=1.5mm, width=1.2mm]}, line width=0.55pt, ovInk},
  oflow/.style={-{Latex[length=1.5mm, width=1.2mm]}, line width=0.6pt, ovOurs},
  note/.style={font=\figfont, text=black, align=center, inner sep=0pt},
  title/.style={font=\figfont\bfseries, text=black, anchor=base west, inner sep=0pt}}}
\newcommand{\ovtree}[4]{%
  \begin{scope}[shift={(#1,#2)}, scale=#3, line width=0.55pt, ovInk]
    \draw (0,0) -- (0.12,0); \draw (0.12,-0.36) -- (0.12,0.36);
    \draw (0.12,0.36) -- (0.3,0.36); \draw (0.3,0.18) -- (0.3,0.54); \draw (0.3,0.54) -- (0.6,0.54); \draw (0.3,0.18) -- (0.45,0.18);
    \draw (0.45,0.09) -- (0.45,0.27); \draw (0.45,0.27) -- (0.6,0.27); \draw (0.45,0.09) -- (0.6,0.09);
    \draw (0.12,-0.36) -- (0.3,-0.36); \draw (0.3,-0.54) -- (0.3,-0.18); \draw (0.3,-0.18) -- (0.6,-0.18); \draw (0.3,-0.54) -- (0.45,-0.54);
    \draw (0.45,-0.63) -- (0.45,-0.45); \draw (0.45,-0.45) -- (0.6,-0.45); \draw (0.45,-0.63) -- (0.6,-0.63);
    \edef\ovlist{#4}%
    \foreach \ovc [count=\ovi] in \ovlist {
      \pgfmathsetmacro{\ovy}{{0.54,0.27,0.09,-0.18,-0.45,-0.63}[\ovi-1]}
      \fill[\ovc] (0.67,\ovy) circle (0.05);}
  \end{scope}}
\newcommand{\ovblack}{ovInk,ovInk,ovInk,ovInk,ovInk,ovInk}

\definecolor{oursbg}{HTML}{FCE8DD}
\newcommand{\deltaval}[1]{\,{\scriptsize\textcolor{gray}{#1}}}
\usepackage{xspace}
\newcommand{\ours}{Synapo\xspace}
\usepackage{enumitem}
\usepackage{multirow}
\usepackage{algorithm}
\usepackage{algpseudocode}
\usepackage{placeins}

\definecolor{cvprblue}{rgb}{0.21,0.49,0.74}
\usepackage[pagebackref,breaklinks,colorlinks,allcolors=cvprblue]{hyperref}
\hypersetup{
  pdftitle={Synapo: Contrastive Character Learning for Image-Based Phylogenetic Inference},
  pdfauthor={Yang Song, Yan Li, Lingfa Meng, Zhongxiang Dai, Samir Bhatt, Hengguan Huang},
  pdfsubject={arXiv preprint}
}

\title{Synapo: Contrastive Character Learning\\for Image-Based Phylogenetic Inference}
\author{%
  \begin{minipage}{0.97\textwidth}
    \centering
    Yang Song\textsuperscript{1}\quad
    Yan Li\textsuperscript{1}\quad
    Lingfa Meng\textsuperscript{1}\quad
    Zhongxiang Dai\textsuperscript{2}\quad
    Samir Bhatt\textsuperscript{1,3,*}\quad
    Hengguan Huang\textsuperscript{1,3,*}\\[6pt]
    \normalsize
    \textsuperscript{1}Section for Health Data Science and AI, Department of Public Health, University of Copenhagen, Denmark\\
    \textsuperscript{2}School of Data Science, The Chinese University of Hong Kong, Shenzhen, China\\
    \textsuperscript{3}MRC Centre for Global Infectious Disease Analysis, School of Public Health, Imperial College London, UK\\[4pt]
    \small
    \textsuperscript{*}Corresponding authors\quad
    \href{mailto:samir.bhatt@sund.ku.dk}{\textcolor{black}{\texttt{samir.bhatt@sund.ku.dk}}}\quad
    \href{mailto:hengguan.huang@sund.ku.dk}{\textcolor{black}{\texttt{hengguan.huang@sund.ku.dk}}}
  \end{minipage}%
}

\makeatletter
\patchcmd{\@maketitle}{\vskip .375in}{\vskip 0pt}{}{}
\patchcmd{\@maketitle}{\vspace*{24pt}}{\vspace*{9pt}}{}{}
\patchcmd{\@maketitle}{\vspace*{12pt}}{\vspace*{0pt}}{}{}
\makeatother
\begin{document}
\maketitle
\begin{strip}
\centering
\begin{tikzpicture}[ovfig]
  \def\yM{1.40}%
  \def\yL{0.60}%
  \useasboundingbox (0,0.48) rectangle (17.44,3.68);

  \node[title] at (0,3.45) {(a) Distance-based methods};
  \node[inner sep=0] (fa) at (0.80,\yM) {\includegraphics[width=1.33cm]{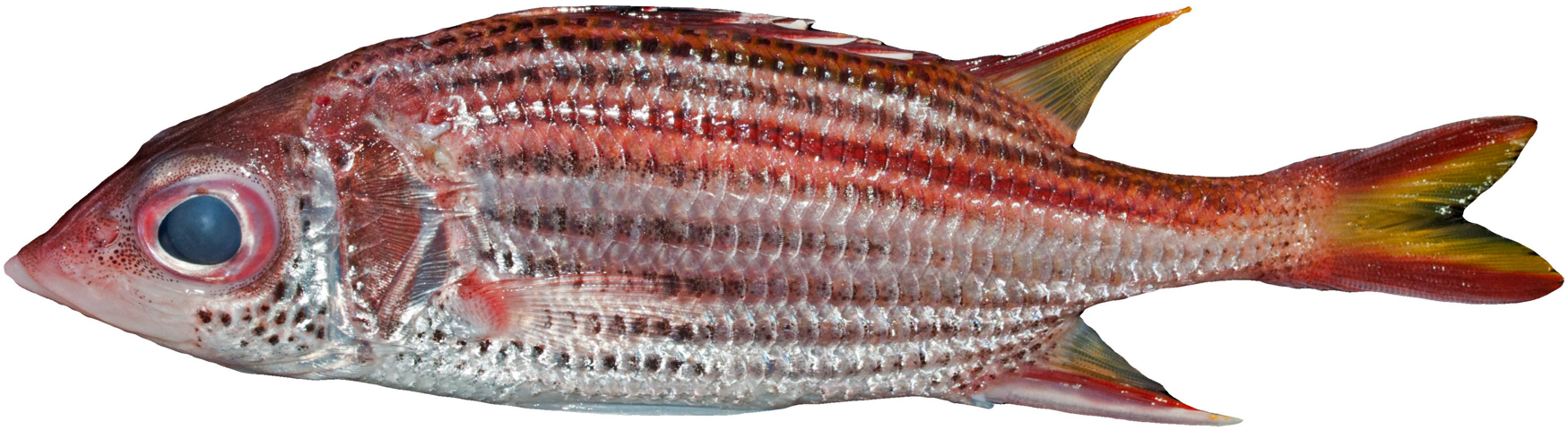}};
  \node[note, anchor=base] at (0.80,\yL) {Photos};
  \node[frozen, minimum width=1.15cm] (im) at (2.50,\yM) {Image\\model};
  \draw[flow] (1.55,\yM) -- (im.west);
  \foreach \k/\c in {0/ovG5, 1/ovG4, 2/ovG3, 3/ovG2, 4/ovG1, 5/ovG0}
    \fill[\c] (3.50,\yM+0.45-\k*0.1535) rectangle ++(0.226,-0.131);
  \node[note, anchor=base] at (3.61,\yL) {Embeddings};
  \draw[flow] (im.east) -- (3.44,\yM);
  \foreach \i in {0,...,4} \foreach \j in {0,...,4} {
    \pgfmathtruncatemacro{\s}{abs(\i-\j)}
    \fill[ovG\s] (5.00+\i*0.1535,\yM+0.375-\j*0.1535) rectangle ++(0.134,-0.134);}
  \node[note, anchor=base] at (5.375,\yL) {Distances};
  \draw[flow] (3.80,\yM) -- (4.94,\yM);
  \node[frozen, minimum width=1.15cm] (nj) at (6.95,\yM) {NJ /\\FastME};
  \draw[flow] (5.83,\yM) -- (nj.west);
  \ovtree{8.00}{\yM}{0.87}{ovD4,ovD4,ovPink,ovD4,ovPink,ovPink}
  \draw[flow] (nj.east) -- (7.96,\yM);
  \ovtree{2.27}{2.80}{0.764}{\ovblack}
  \node[note, anchor=west] at (2.95,2.80) {Reference trees};
  \draw[-{Latex[length=1.5mm, width=1.2mm]}, line width=0.55pt, ovGray, dashed] (2.50,2.33) -- (im.north);
  \node[note, anchor=west] at (2.64,2.08) {Fit distances};

  \draw[ovGray!60, line width=0.5pt] (8.92,0.55) -- (8.92,3.62);

  \node[title] at (9.12,3.45) {(b) Synapo};
  \node[inner sep=0] (fb) at (9.785,\yM) {\includegraphics[width=1.33cm]{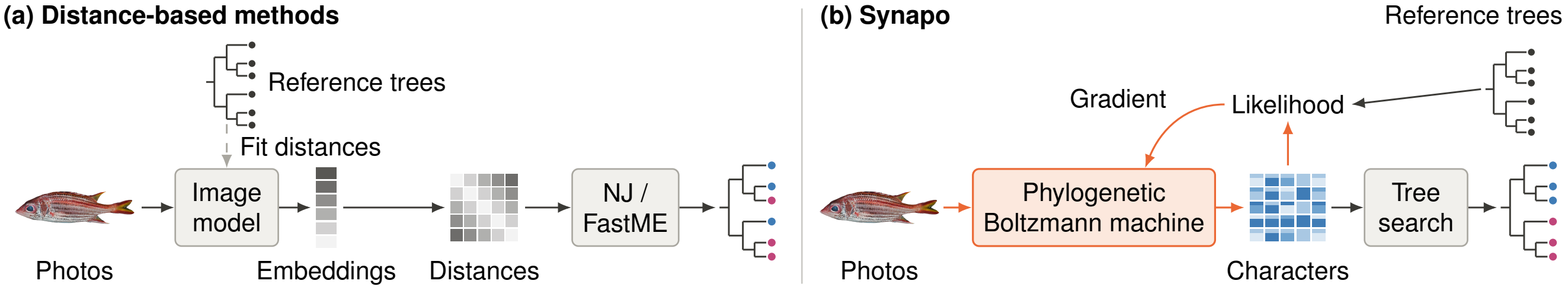}};
  \node[note, anchor=base] at (9.785,\yL) {Photos};
  \node[ours, minimum width=2.70cm] (pbm) at (12.18,\yM) {Phylogenetic\\Boltzmann machine};
  \draw[oflow] (10.50,\yM) -- (pbm.west);
  \foreach \i/\col in {0/{2,1,3,2,4,3,1,4,2,1}, 1/{2,4,2,4,2,4,2,4,2,4}, 2/{2,3,1,2,4,1,3,4,2,3},
                       3/{2,2,4,4,2,2,4,4,2,2}, 4/{2,1,3,2,4,3,1,4,2,1}}
    \foreach \s [count=\r from 0] in \col {
      \pgfmathsetmacro{\yt}{\yM+0.375-0.1535*int(\r/2)-0.046*mod(\r,2)}
      \pgfmathsetmacro{\hh}{ifthenelse(mod(\r,2)==0,0.046,0.088)}
      \fill[ovD\s] (13.92+\i*0.173,\yt) rectangle ++(0.152,-\hh);}
  \node[note, anchor=base] at (14.345,\yL) {Characters};
  \draw[oflow] (pbm.east) -- (13.86,\yM);
  \node[frozen, minimum width=1.15cm] (ts) at (15.775,\yM) {Tree\\search};
  \draw[flow] (14.83,\yM) -- (ts.west);
  \ovtree{16.72}{\yM}{0.87}{ovD4,ovD4,ovD4,ovPink,ovPink,ovPink}
  \draw[flow] (ts.east) -- (16.68,\yM);
  \node[note, inner sep=2pt] (lik) at (14.345,2.55) {Likelihood};
  \draw[oflow] (14.345,\yM+0.47) -- (lik.south);
  \ovtree{16.55}{2.72}{0.764}{\ovblack}
  \node[note, anchor=base east] at (17.42,3.45) {Reference trees};
  \draw[flow] (16.50,2.72) -- (lik.east);
  \draw[oflow] (lik.west) to[out=180, in=68] (12.75,\yM+0.44);
  \node[note] at (12.45,2.62) {Gradient};
\end{tikzpicture}
\captionsetup{hypcap=false}
\captionof{figure}{\textbf{Learning visual evidence for phylogenetic inference.}
(a) Distance-based methods infer trees from image-embedding distances.
(b) \ours trains visual characters with a topology-contrastive loss using reference relationships. At test time, a standard phylogenetic tool infers a new tree from the learned characters.
Orange marks learned components and training signals.}
\captionsetup{hypcap=true}
\label{fig:teaser}
\end{strip}

\begin{abstract}
Inferring evolutionary relationships from photographs requires more than visual similarity.
Visual foundation models provide rich continuous features, but these representations are not explicitly trained to distinguish candidate tree topologies.
Meanwhile, established maximum-likelihood tools infer evolutionary relationships from character states, requiring a suitable representation to connect continuous visual features to their discrete-state models.
We introduce \ours, a phylogenetic Boltzmann machine that learns discrete visual features, called characters, with soft state assignments.
To learn characters that distinguish tree structures, we design a topology-contrastive loss that compares candidate-tree likelihoods and favors the relationships specified by training reference trees.
Experiments on synthetic and real-world benchmarks show improvements over strong image-based baselines, with ablations and feature analyses examining the role of each design choice.
\end{abstract}

\section{Introduction}
\label{sec:intro}

Digitized natural history collections provide photographs for studying evolutionary relationships~\cite{hedrick2020digitization}.
We consider learning from species with known relationships and inferring a tree for new species from their photographs.
The difficulty is that appearance reflects several processes: unrelated species can acquire similar traits, while individuals of one species can vary in pose, colour and shape.
Phylogenetic inference requires features that distinguish shared ancestry from these sources of variation.

Visual foundation models provide rich continuous features for comparing species~\cite{simeoni2025dinov3,gu2025bioclip2}.
Their pretraining objectives capture visual similarity, but do not explicitly train features to distinguish candidate evolutionary trees.
Reference relationships also supervise embedding distances, hierarchical prototypes and discrete codes~\cite{jiang2023depp,hunt2022rove,manogaran2025hcompnet,elhamod2023phylonn}.
We seek to train representations by how well they distinguish competing tree structures, or \emph{topologies}.

Established tools, including RAxML-NG and IQ-TREE\,2, provide efficient likelihood evaluation and tree search~\cite{kozlov2019raxmlng,minh2020iqtree2}.
These tools support discrete-state models whose inputs are \emph{characters}: features with a shared set of possible states across the species being compared.
They score each candidate tree under a model of how the character states evolve along its branches~\cite{felsenstein1981,lewis2001}.
Using continuous foundation-model features with these models therefore requires suitable state assignments.
Quantization provides compatible inputs, but a separate learning objective is needed to train these character states to distinguish candidate topologies.

We introduce \ours, a \emph{phylogenetic \mbox{Boltzmann} machine} that learns soft visual characters (\cref{fig:teaser}).
For each group of four training species, our topology-contrastive loss scores the same character assignments on three candidate trees and favors the reference topology.
Gradients through the soft assignments turn relationship labels into representation supervision, without character-level annotations.
Each restricted Boltzmann machine (RBM) layer combines this supervision with a generative objective that models its input features.
At test time, RAxML-NG infers a tree for unseen species directly from the learned characters.

We evaluate generalization to unseen species on synthetic organisms, fish families and beetle subfamilies.
\ours achieves the lowest quartet error among the evaluated baseline variants on each benchmark.
Ablations test the loss, training and output choices, while probes assess how well the learned representations encode discrete generating traits.

Our contributions are:
\begin{itemize}[leftmargin=*,itemsep=1pt,topsep=2pt]
\item \textbf{A character-learning perspective.} We formulate image-based phylogenetic inference as learning visual characters that distinguish tree topologies and can be used directly by established likelihood-based tools.
\item \textbf{A topology-contrastive learning method.} We propose \ours, which combines candidate-tree likelihood comparisons with generative learning. Relationship labels supervise its soft characters without character-level annotations (\cref{sec:method}).
\item \textbf{Empirical validation.} Experiments show improved inference on unseen synthetic organisms, fish and beetles. Ablations test the training choices, while probes measure the trait information in the learned representations (\cref{sec:exp}).
\end{itemize}

\section{Related Work}
\label{sec:related}

\subsection{Phylogeny-guided visual representations}
BioCLIP and BioCLIP\,2 learn transferable features from biological images~\cite{stevens2024bioclip,gu2025bioclip2}.
Other methods use known evolutionary relationships to structure the representation: Phylo-NN organizes discrete codes by ancestry~\cite{elhamod2023phylonn}, and HComP-Net learns hierarchical prototypes for shared rather than species-specific traits~\cite{manogaran2025hcompnet}.
These objectives organize features within a known hierarchy; they do not train character-state assignments to distinguish candidate trees under an evolutionary model.

DEPP learns evolutionary distances for placing samples in an existing tree~\cite{jiang2023depp}, so its placement procedure requires a tree at test time.
Closer to our setting, Brandenburg et al.\ use a quartet loss to learn feature distances consistent with reference relationships~\cite{brandenburg2025quartet}.
That loss supervises distances, not the character states used in likelihood-based inference.
\ours instead compares the likelihoods of candidate trees computed from soft character assignments, directly training the features used by the downstream inference tool.

\subsection{Character-based phylogenetic inference}
Rove-Tree-11 uses metric-learned features in Bayesian tree inference~\cite{hunt2022rove}.
Subsequent work combines visual and molecular evidence~\cite{hunt2025totalevidence}, or aligns images with morphological descriptions and infers trees from the resulting continuous traits~\cite{liu2026morphology}.
These pipelines connect learned features to statistical inference, but do not train those features by contrasting candidate-tree likelihoods.

Likelihood mapping compares normalized quartet likelihoods for fixed observations~\cite{strimmer1997likelihood}.
Differentiable frameworks also provide gradients of phylogenetic likelihoods~\cite{fourment2023automatic,fourment2024torchtree}.
These methods supply the scoring and differentiation tools, but not a supervised objective for learning characters from images.
We define that objective using reference quartet relationships as targets.
Gradients through the soft state assignments train the visual representation, and the same assignments become the inputs to maximum-likelihood tree search.

\section{Background: Phylogenetic Inference}
\label{sec:background}

\paragraph{Trees and characters.}
A phylogenetic tree represents species as leaves and their relationships as a branching structure, or \emph{topology}.
The topology specifies species groupings; branch lengths measure evolutionary change.
A \emph{clade} contains an ancestor and all its descendants.
A character matrix $D$ stores one species per row and one character per column.
Characters can be aligned DNA or protein sequence positions~\cite{felsenstein1981,minh2020iqtree2}, or measured morphological traits with discrete states or continuous values~\cite{lewis2001,felsenstein1973,parinsfukuchi2018}.
Our model learns these columns from images and represents each species by weights over the possible states of each character.

\paragraph{Likelihood and search.}
For a tree structure $T$, branch lengths $b$ and evolutionary parameters $\psi$, Felsenstein's pruning algorithm evaluates $p(D\mid T,b,\psi)$ by summing over possible ancestral states~\cite{felsenstein1981}.
Maximum-likelihood inference seeks
\begin{equation}
(\widehat T,\widehat b,\widehat\psi)
\in \arg\max_{T,b,\psi}\log p(D\mid T,b,\psi).
\label{eq:ml_background}
\end{equation}
Likelihood evaluation assigns a score to a candidate tree with given branch lengths and model parameters.
Tree search repeatedly evaluates candidate structures and optimizes these quantities to find a high-scoring tree.
For continuous traits evolving under Brownian motion, the corresponding likelihood integrates over ancestral values~\cite{felsenstein1973}.

\paragraph{Established software.}
Neighbor joining and FastME efficiently infer trees from distances~\cite{saitou1987nj,lefort2015fastme}.
RAxML-NG provides optimized likelihood evaluation, tree search and parallel execution~\cite{kozlov2019raxmlng}.
IQ-TREE\,2 also supports model selection and branch-support estimation~\cite{minh2020iqtree2}, while RevBayes supports Bayesian models and posterior sampling of trees and parameters~\cite{hohna2016revbayes}.
These tools infer trees from given features.
\ours learns features from images and uses RAxML-NG for the final search.

\section{Phylogenetic Boltzmann Machine}
\label{sec:method}

\begin{figure*}[t]
\centering
\begin{tikzpicture}[ovfig]
  \def\yA{2.86}%
  \def\yG{4.25}%
  \def\yB{0.85}%
  \def\yLA{1.93}%
  \def\yLB{0.30}%
  \useasboundingbox (0,0) rectangle (17.44,4.65);

  \newcommand{\ovquartet}[6]{%
    \begin{scope}[shift={(#1,#2)}]
      \draw[\ovqc, line width=\ovqw] (-0.24,0.10) -- (-0.1,0) -- (-0.24,-0.10);
      \draw[\ovqc, line width=\ovqw] (-0.1,0) -- (0.1,0);
      \draw[\ovqc, line width=\ovqw] (0.24,0.10) -- (0.1,0) -- (0.24,-0.10);
      \node[inner sep=0pt, text=black] at (-0.33,0.13) {#3};
      \node[inner sep=0pt, text=black] at (-0.33,-0.13) {#4};
      \node[inner sep=0pt, text=black] at (0.33,0.13) {#5};
      \node[inner sep=0pt, text=black] at (0.33,-0.13) {#6};
    \end{scope}}

  \node[title] at (0,4.18) {Training};
  \node[inner sep=0] (p0) at (0.52,\yA+0.31) {\includegraphics[width=1.0cm]{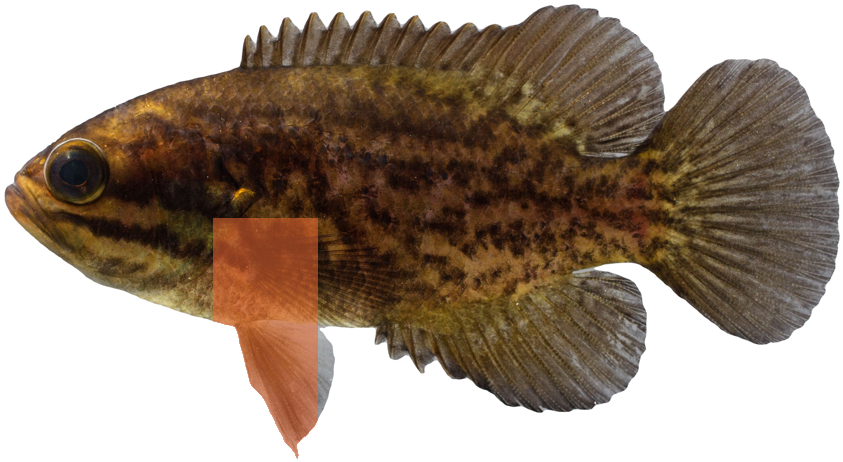}};
  \node[inner sep=0] (p1) at (1.62,\yA+0.31) {\includegraphics[width=1.0cm]{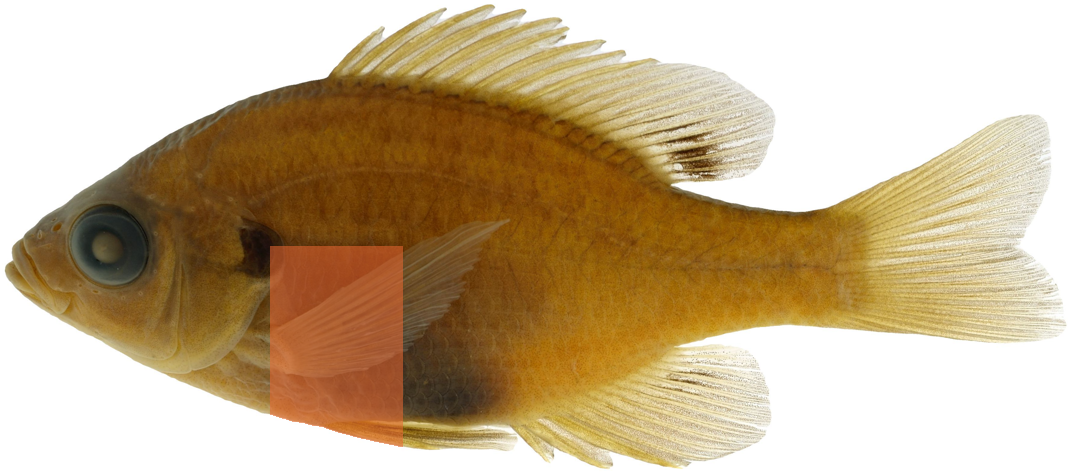}};
  \node[inner sep=0] (p2) at (0.52,\yA-0.31) {\includegraphics[width=1.0cm]{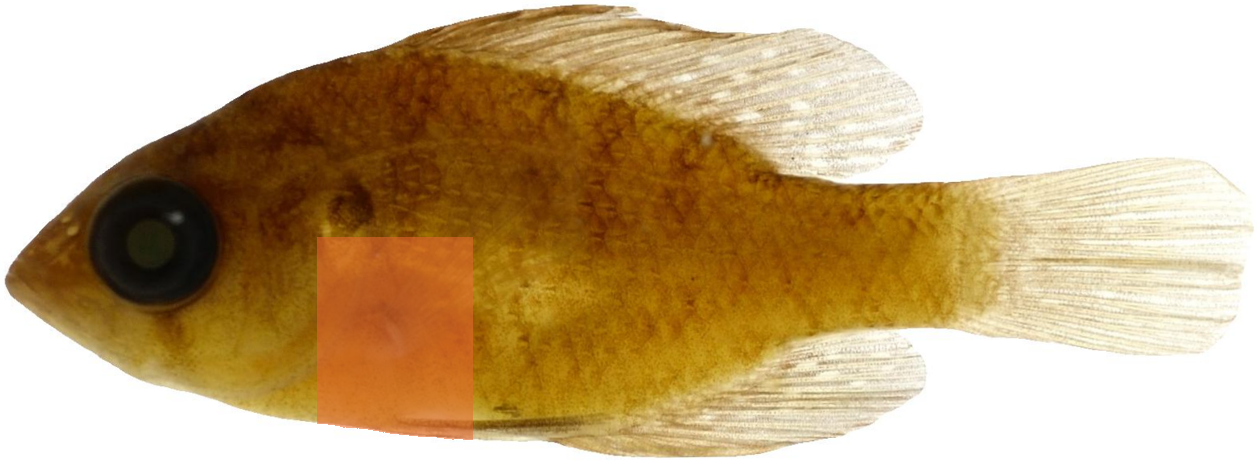}};
  \node[inner sep=0] (p3) at (1.62,\yA-0.31) {\includegraphics[width=1.0cm]{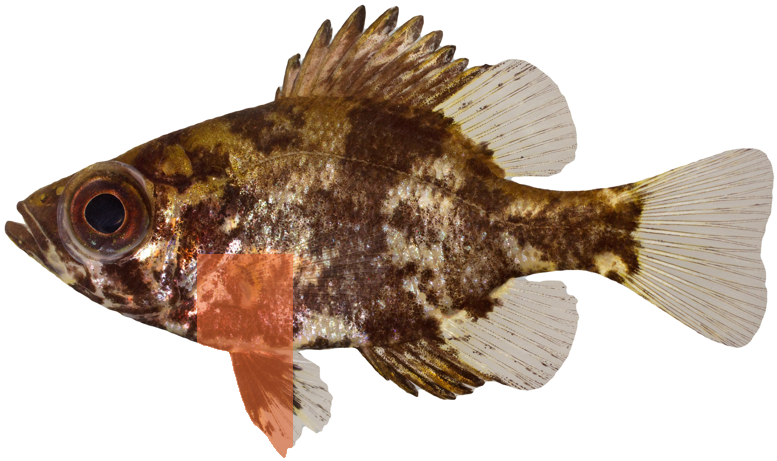}};

  \node[trapezium, trapezium angle=72, shape border rotate=270, draw=ovGray, fill=ovGrayF, line width=0.5pt,
        minimum height=0.95cm, minimum width=1.25cm, inner sep=1pt] (encA) at (3.15,\yA) {DINOv3};
  \draw[flow] (2.22,\yA) -- (encA.west);

  \node[ours, minimum width=1.75cm] (l1) at (5.25,\yA) {RBM layer 1};
  \node[ours, minimum width=1.75cm] (l2) at (7.40,\yA) {RBM layer 2};
  \begin{scope}[on background layer]
    \node[draw=ovOurs, dashed, line width=0.5pt, rounded corners=3pt, fill=ovOursF!35, fit=(l1)(l2), inner xsep=6pt, inner ysep=5pt] (pbmA) {};
  \end{scope}
  \node[note, anchor=north] at (6.325,\yLA) {Phylogenetic Boltzmann machine};
  \draw[flow] (encA.east) -- (pbmA.west);
  \draw[oflow] (l1.east) -- (l2.west);

  \node[frozen, minimum width=1.55cm] (QA) at (9.80,\yA) {Character\\map $Q$};
  \draw[oflow] (pbmA.east) -- (QA.west);

  \begin{scope}[shift={(11.05,\yA)}]
    \foreach \r/\a/\b/\c in {0/0.62/0.18/0.12, 1/0.55/0.25/0.12, 2/0.10/0.12/0.62, 3/0.06/0.20/0.58} {
      \pgfmathsetmacro{\yy}{0.33-\r*0.22}
      \pgfmathsetmacro{\xa}{0.9*\a}\pgfmathsetmacro{\xb}{\xa+0.9*\b}\pgfmathsetmacro{\xc}{\xb+0.9*\c}
      \fill[ovD4] (0,\yy-0.08) rectangle (\xa,\yy+0.08);
      \fill[ovD3] (\xa,\yy-0.08) rectangle (\xb,\yy+0.08);
      \fill[ovD2] (\xb,\yy-0.08) rectangle (\xc,\yy+0.08);
      \fill[ovD1] (\xc,\yy-0.08) rectangle (0.9,\yy+0.08);
    }
  \end{scope}
  \node[note, anchor=north] at (11.50,\yLA) {Soft characters};
  \draw[oflow] (QA.east) -- (10.95,\yA);

  \def\ovqc{ovGray}\def\ovqw{0.5pt}\ovquartet{13.55}{\yA+0.56}{A}{C}{B}{D}
  \def\ovqc{ovOurs}\def\ovqw{0.8pt}\ovquartet{13.55}{\yA}{A}{B}{C}{D}
  \def\ovqc{ovGray}\def\ovqw{0.5pt}\ovquartet{13.55}{\yA-0.56}{A}{D}{B}{C}
  \fill[ovGray] (14.02,\yA+0.49) rectangle (14.24,\yA+0.63);
  \fill[ovOurs] (14.02,\yA-0.07) rectangle (14.67,\yA+0.07);
  \fill[ovGray] (14.02,\yA-0.63) rectangle (14.17,\yA-0.49);
  \node[note, anchor=north] at (13.95,\yLA) {Candidate likelihoods};
  \draw[oflow] (12.05,\yA) -- (13.00,\yA);

  \node[ours, minimum width=2.8cm, minimum height=0.6cm] (toploss) at (13.65,\yG) {Topology-contrastive\\loss};
  \draw[oflow] (13.65,\yA+0.91) -- (toploss.south);
  \ovtree{16.10}{\yA}{0.62}{\ovblack}
  \node[note, anchor=north] at (16.30,\yLA) {Reference tree};
  \draw[flow] (16.05,\yA) -- (15.65,\yA) |- (toploss.east);

  \draw[ovOurs, line width=0.65pt, dashed] (toploss.west) -- (5.25,\yG);
  \draw[ovOurs, line width=0.65pt, dashed, -{Latex[length=1.5mm, width=1.2mm]}] (5.25,\yG) -- (l1.north);
  \draw[ovOurs, line width=0.65pt, dashed, -{Latex[length=1.5mm, width=1.2mm]}] (7.40,\yG) -- (l2.north);
  \node[fill=white, inner sep=2pt] at (10.60,\yG) {Gradient};

  \draw[ovGray!60, line width=0.4pt] (0,1.53) -- (17.44,1.53);
  \node[title] at (0,1.21) {Inference};
  \node[inner sep=0] at (1.07,\yB) {\includegraphics[width=1.5cm]{fig/overview/test.png}};
  \node[trapezium, trapezium angle=72, shape border rotate=270, draw=ovGray, fill=ovGrayF, line width=0.5pt,
        minimum height=0.95cm, minimum width=1.25cm, inner sep=1pt] (encB) at (3.15,\yB) {DINOv3};
  \draw[flow] (1.95,\yB) -- (encB.west);
  \node[ours, minimum width=4.32cm] (pbmB) at (6.325,\yB) {Phylogenetic Boltzmann machine};
  \draw[flow] (encB.east) -- (pbmB.west);
  \node[frozen, minimum width=1.55cm] (QB) at (9.80,\yB) {Character\\map $Q$};
  \draw[oflow] (pbmB.east) -- (QB.west);
  \begin{scope}[shift={(10.985,\yB-0.35)}]
    \foreach \i in {0,...,6} \foreach \j in {0,...,4} {
      \pgfmathtruncatemacro{\s}{mod(\i*7+\j*3+\i*\j,4)+1}
      \fill[ovD\s] (\i*0.15,\j*0.14) rectangle (\i*0.15+0.13,\j*0.14+0.12);
    }
  \end{scope}
  \node[note, anchor=north] at (11.50,\yLB) {Soft characters};
  \draw[flow] (QB.east) -- (10.91,\yB);
  \node[frozen, minimum width=1.65cm] (rax) at (13.95,\yB) {RAxML-NG};
  \draw[flow] (12.10,\yB) -- (rax.west);
  \ovtree{16.10}{\yB}{0.62}{\ovblack}
  \draw[flow] (rax.east) -- (16.05,\yB);
  \node[note, anchor=north] at (16.30,\yLB) {Inferred tree};
\end{tikzpicture}
\caption{\textbf{Contrastive character learning and phylogenetic inference.}
Training (top): a fixed soft-assignment map $Q$ converts RBM activations into character-state weights; its state centers and variances are fitted on training activations. For four species ($A$--$D$) and one image region, the topology-contrastive loss compares the three candidate-tree likelihoods against the reference relationship. Its gradients train each RBM layer alongside a generative objective.
Inference (bottom): RAxML-NG takes the final assignments from all regions and infers a tree for the new species. Grey: fixed components; orange: trained components and supervision; blue: inputs.}
\label{fig:method}
\end{figure*}

\paragraph{Overview.}
We learn visual features that help the inference tool compare candidate trees.
\ours combines an RBM stack that produces soft characters, a topology-contrastive loss that learns from reference relationships, and an interface to maximum-likelihood tree search.
We use RBMs because each hidden unit is a probabilistic latent variable that can be read directly as one character, and the generative term regularizes training when few species are available.
\Cref{fig:teaser} contrasts this design with distance learning; \cref{fig:method} shows its training and inference workflow.

\paragraph{Problem setting.}
We study image-based phylogenetic inference for previously unseen species.
The input for species $i$ is a set $\mathcal I_i=\{I_i^{(m)}\}_{m=1}^{M_i}$ of $M_i$ photographs.
Training groups have reference trees $T_{\mathrm{ref}}$, and separate validation groups select settings and checkpoints.
Given the image sets of $n$ test species, our goal is to infer an unrooted tree $\widehat T$ whose leaves are those species.
Their reference relationships are unavailable to the inference procedure.
\label{sec:setting}

\subsection{From images to soft characters}
\label{sec:characters}
The visual encoder produces continuous features for individual photographs.
Tree inference needs a common set of characters for comparing species, so we aggregate image features into species-level state assignments.
Each image is divided into $R$ fixed regions.
For region $p$ of image $I_i^{(m)}$, we average the patch features from a frozen DINOv3 encoder~\cite{simeoni2025dinov3} to obtain $x_{ip}^{(m)}$.
An RBM stack shared across regions maps this vector to mean hidden activations, which form the learned representation.
For layer $\ell$, with weights $W_\ell$, hidden biases $c_\ell$ and hidden vector $h^{(\ell)}$, the mean is
\begin{equation}
u^{(\ell)} = \mathbb{E}\big[h^{(\ell)} \mid u^{(\ell-1)}\big] = \sigma_\ell\big(c_\ell + W_\ell^{\top} u^{(\ell-1)}\big).
\label{eq:mean}
\end{equation}
Here $u^{(\ell-1)}$ is the input to layer $\ell$.
We obtain $u^{(0)}$ by whitening and standardizing region features, with both transforms fitted on training data.
The activation $\sigma_\ell$ is sigmoid for the first layer's Bernoulli units and identity for the second layer's linear units.
The mean activations of the first layer become the inputs to the second.

A hidden unit at a given region defines one character across all species.
The character map converts its activations into state weights.
With $J$ units and $R$ regions, the final representation has $RJ$ character columns.
We define $K=4$ states per character from clusters of activation values.
This four-state representation uses the same symmetric evolutionary model and RAxML-NG input format across datasets.
The state labels index activation clusters for each unit; the evolutionary model treats all labels symmetrically.
After initialization, we standardize the training activations and fit one-dimensional $k$-means to each unit $j$.
This gives state centers $\mu_{jk}$ and a within-state variance $\sigma_j^2$.
For species $i$, we average the standardized activation over its photographs to obtain $y_{ij}$.
The sampling variance $\nu_{ij}$ describes the uncertainty in this mean.
We convert the mean and its variance into soft state weights, omitting region and layer indices for readability:
\begin{equation}
\begin{split}
a_{ij}(k) \propto{} & (1-\varepsilon)\,\mathcal{N}\big(y_{ij}; \mu_{jk}, \sigma_j^2 + \nu_{ij}\big) \\
& + \varepsilon\,\mathcal{N}\big(y_{ij}; \bar{\mu}_j, \sigma_j^2 + \beta_j + \nu_{ij}\big),
\end{split}
\label{eq:evidence}
\end{equation}
normalized so that $\sum_{k=1}^{K}a_{ij}(k)=1$.
Here $\mathcal N(y;\mu,v)$ is a Gaussian density evaluated at $y$, with mean $\mu$ and variance $v$.
The quantities $\bar\mu_j$ and $\beta_j$ are the mean and variance of the state centers, and $\varepsilon$ weights the second mixture component.
The first term assigns greater weight to nearby state centers and accounts for uncertainty in the species mean.
The second term is the same for every state and reduces confidence when an observation is far from all centers.
We denote this soft-assignment mapping by $Q_\ell$.
Its fitted centers, variances and standardization statistics remain fixed during joint training.
The RBM changes its activations relative to these centers, so the topology loss can update the state weights through a differentiable map.

\subsection{Topology-contrastive character learning}
\label{sec:topology}
We train characters by comparing how well they support the reference relationship and its alternatives.
This relative comparison rewards character assignments that distinguish the target structure.
A quartet $S=\{A,B,C,D\}$ consists of four training species, using features from the same image region.
The three possible unrooted binary trees are $\mathcal T(S)=\{AB|CD,AC|BD,AD|BC\}$, where $AB|CD$ places $A,B$ on one side of the internal edge and $C,D$ on the other.
We sample quartets for which the reference tree $T_{\mathrm{ref}}$ identifies a unique target structure $T^\star$.

\begin{samepage}
We score all three trees using the same character assignments.
For topology $T$, the mean log likelihood across characters is
\begin{equation}
s_\ell(T) = \frac{1}{J} \sum_{j=1}^{J} \log \sum_{z} p\big(z \mid T, b_T\big) \prod_{i \in S} a_{ij}(z_i).
\label{eq:score}
\end{equation}
\end{samepage}
The vector $z$ assigns states to the four leaves and two internal nodes; $z_i$ is the state at leaf $i$.
The distribution $p(z\mid T,b_T)$ follows a symmetric four-state evolutionary model with gamma-distributed rates~\cite{jukes1969,yang1994gamma}.
Changes between distinct states have equal rates (the Mk model at $K=4$~\cite{lewis2001}); the state labels come from learned visual clusters.
Felsenstein pruning computes the sum over states by dynamic programming~\cite{felsenstein1981}.
For each candidate tree, we fit its five branch lengths $b_T$ by Newton iterations using the current character assignments.
We then differentiate its score with respect to the assignments, treating the fitted branch lengths as constants.

We turn these scores into a learning objective using a softmax and the reference target:
\begin{align}
P_\ell(T) &= \frac{\exp\big(s_\ell(T)/\tau\big)}{\sum_{U \in \mathcal{T}(S)} \exp\big(s_\ell(U)/\tau\big)}, \nonumber\\
\mathcal{L}_{\mathrm{top}}^{(\ell)} &= -\,\mathbb{E}_S \log P_\ell(T^\star).
\label{eq:loss}
\end{align}
Here $\tau>0$ is a fixed temperature, $P_\ell$ is the softmax distribution over the three candidates, and $U$ indexes candidate trees.
The expectation averages over sampled training quartets.
Each quartet forms a three-class training example with a reference-tree target.
Increasing all three scores equally leaves the loss unchanged.
The loss rewards assignments that favor the target over its alternatives.
Gradients through these assignments turn relationship labels into supervision for the visual representation (\cref{app:gradient}).

\subsection{Layerwise joint training}
\label{sec:pbm}
The topology loss trains characters to distinguish relationships, while the generative loss models the features entering each layer.
Following hybrid generative--discriminative RBMs~\cite{larochelle2008classification,larochelle2012learning}, we optimize both objectives on the same parameters:
\begin{equation}
\mathcal J_\ell = \mathcal{L}^{(\ell)}_{\mathrm{gen}} + \lambda_\ell\, \mathcal{L}^{(\ell)}_{\mathrm{top}}.
\label{eq:objective}
\end{equation}
Here $\mathcal J_\ell$ is the layer's objective, $\mathcal L_{\mathrm{gen}}^{(\ell)}$ is its RBM negative log likelihood, and $\lambda_\ell$ weights the topology term.
The generative gradient is approximated by contrastive divergence (CD)~\cite{hinton2002cd}; both terms update $W_\ell$ and $c_\ell$.
We train one layer at a time, combining both losses within that layer and freezing the earlier layers~\cite{hinton2006dbn}.
The first layer thus learns from reference relationships before its outputs become the second layer's inputs.

After initializing a layer, we fit $Q_\ell$ and set $\tau$ and $\lambda_\ell$ using initial batches.
These values remain fixed during joint training.
We select the best validation checkpoint before training the next layer.
\cref{app:method} gives the pseudocode (Algorithm~\ref{alg:pbm}), initialization, calibration and hyperparameters.

\subsection{Interface to phylogenetic inference}
\label{sec:export}
\begin{table*}[t]
\centering
\caption{\textbf{Phylogenetic inference on synthetic organisms.}
S0 uses the base trait-evolution model; S1 adds ecological shifts towards shared trait states. Results cover 126 test tasks per condition across 5 simulated worlds. Each baseline family is represented by the tree-building variant with the best mean rank across benchmarks; all 29 variants appear in \cref{app:results}. Lowest errors are bold.}
\label{tab:toy}
\small
\begin{tabular}{lcccccccc}
\toprule
 & \multicolumn{4}{c}{S0: base trait model} & \multicolumn{4}{c}{S1: added ecological shifts} \\
\cmidrule(lr){2-5}\cmidrule(l){6-9}
Method & Quartet\,$\downarrow$ & nRF\,$\downarrow$ & nAS\,$\downarrow$ & CID\,$\downarrow$ & Quartet\,$\downarrow$ & nRF\,$\downarrow$ & nAS\,$\downarrow$ & CID\,$\downarrow$ \\
\midrule
\rowcolor{oursbg} \textbf{Synapo (ours)} & \textbf{0.181} & \textbf{0.391} & \textbf{0.205} & \textbf{0.273} & \textbf{0.243} & \textbf{0.484} & \textbf{0.251} & \textbf{0.333} \\
\midrule
\multicolumn{9}{l}{\textit{Foundation-model similarity}} \\
\quad DINOv3~\cite{simeoni2025dinov3} $\to$ FastME & 0.285 & 0.540 & 0.283 & 0.381 & 0.394 & 0.651 & 0.360 & 0.487 \\
\quad CLIP~\cite{radford2021clip} $\to$ FastME & 0.283 & 0.552 & 0.289 & 0.380 & 0.389 & 0.653 & 0.359 & 0.477 \\
\quad BioCLIP\,2~\cite{gu2025bioclip2} $\to$ FastME & 0.289 & 0.538 & 0.284 & 0.377 & 0.399 & 0.655 & 0.362 & 0.484 \\
\midrule
\multicolumn{9}{l}{\textit{Characters without phylogenetic supervision}} \\
\quad PCA $\to$ CONTML & 0.393 & 0.781 & 0.441 & 0.548 & 0.422 & 0.808 & 0.463 & 0.577 \\
\quad $k$-means chars. $\to$ IQ-TREE & 0.275 & 0.563 & 0.297 & 0.384 & 0.311 & 0.621 & 0.325 & 0.426 \\
\quad VQ-VAE~\cite{vandenoord2017vqvae} chars. $\to$ IQ-TREE & 0.303 & 0.578 & 0.307 & 0.407 & 0.357 & 0.643 & 0.350 & 0.462 \\
\midrule
\multicolumn{9}{l}{\textit{Trained with reference trees}} \\
\quad DEPP-style~\cite{jiang2023depp} $\to$ FastME & 0.291 & 0.545 & 0.285 & 0.381 & 0.313 & 0.587 & 0.311 & 0.410 \\
\quad Hunt \& Pedersen~\cite{hunt2022rove} $\to$ FastME & 0.359 & 0.616 & 0.333 & 0.446 & 0.430 & 0.713 & 0.401 & 0.527 \\
\quad HComP-Net~\cite{manogaran2025hcompnet} $\to$ FastME & 0.379 & 0.635 & 0.344 & 0.467 & 0.490 & 0.777 & 0.457 & 0.595 \\
\quad Phylo-NN~\cite{elhamod2023phylonn} $\to$ NJ & 0.451 & 0.801 & 0.457 & 0.579 & 0.497 & 0.843 & 0.495 & 0.625 \\
\midrule
\textit{Generating chars. $\to$ RAxML-NG (reference)} & 0.055 & 0.143 & 0.079 & 0.108 & 0.150 & 0.288 & 0.148 & 0.211 \\
\textit{Random tree} & 0.659 & 0.990 & 0.688 & 0.830 & 0.659 & 0.990 & 0.688 & 0.830 \\
\bottomrule
\end{tabular}

\end{table*}
For $n$ test species, the frozen image encoder and trained stack of $L$ RBM layers produce regional hidden activations.
We aggregate these activations over each species' photographs and apply the final map $Q_L$ to obtain its state weights.
Concatenating the regions gives $A\in[0,1]^{n\times RJ\times K}$, where $J$ is the number of final-layer characters per region.
RAxML-NG reads this tensor as a probabilistic alignment~\cite{kozlov2019raxmlng}: rows correspond to species, columns to region--unit pairs, and each entry contains $K$ state weights.
With the representation fixed, RAxML-NG searches for a new tree and optimizes its branch lengths from these assignments (\cref{app:method}).

\section{Experiments}
\label{sec:exp}

We evaluate inference on unseen species groups, then test the loss, training and soft-output interface through ablations.
Probes, regional analyses and clade recovery examine the learned representation and the relationships it supports.

\subsection{Experimental setup}
\label{sec:setup}
\paragraph{Datasets and protocol.}
\emph{Toy} provides known evolutionary relationships and controlled variation in appearance.
It contains five independently simulated worlds, each with a tree of 2{,}000 species and 256 evolving characters, inspired by Caminalcules~\cite{camin1965}.
S0 uses the base trait-evolution model.
S1 adds shifts in six visible traits under three ecological conditions, allowing unrelated species to look alike.
Each condition has 126 test tasks, each requiring one tree for a group of 16, 32 or 64 species.
\emph{Fish} evaluates transfer to real photographs.
We match Fish-Vista images~\cite{mehrab2025fishvista} to the molecular Fish Tree of Life~\cite{rabosky2018,chang2019fishtree}, holding out 30 families across five folds for 105 test tasks.
\emph{Rove-Tree-11}~\cite{hunt2022rove} contains 215 species from three beetle subfamilies.
We rotate the held-out subfamily, use three seeds per split and report the published standard split separately.
Preprocessing is fitted on training data; validation groups select settings and checkpoints.
Test reference trees are used only for evaluation (\cref{app:method,app:data}).

\begin{table}[t]
\centering
\caption{\textbf{Phylogenetic inference on 30 held-out fish families.} Results are aggregated over 105 test tasks from 5 folds. The four tree distances measure disagreement with the molecular reference tree; genus recovery measures how often genus-level groups in the reference tree are recovered.}
\label{tab:fish}
\footnotesize
\setlength{\tabcolsep}{1.7pt}
\begin{tabular}{lccccc}
\toprule
Method & Quartet\,$\downarrow$ & nRF\,$\downarrow$ & nAS\,$\downarrow$ & CID\,$\downarrow$ & Genus\,$\uparrow$ \\
\midrule
\rowcolor{oursbg} \textbf{Synapo (ours)} & \textbf{0.450} & \textbf{0.831} & \textbf{0.470} & \textbf{0.599} & \textbf{0.389} \\
\midrule
\multicolumn{6}{l}{\textit{Foundation-model similarity}} \\
\quad DINOv3 $\to$ FastME & 0.513 & 0.889 & 0.525 & 0.670 & 0.264 \\
\quad CLIP $\to$ FastME & 0.514 & 0.884 & 0.522 & 0.663 & 0.255 \\
\quad BioCLIP\,2 $\to$ FastME & 0.494 & 0.862 & 0.503 & 0.643 & 0.328 \\
\midrule
\multicolumn{6}{l}{\textit{Characters without phylogenetic supervision}} \\
\quad PCA $\to$ CONTML & 0.533 & 0.916 & 0.547 & 0.692 & 0.188 \\
\quad $k$-means chars. $\to$ IQ-TREE & 0.479 & 0.870 & 0.505 & 0.636 & 0.304 \\
\quad VQ-VAE chars. $\to$ IQ-TREE & 0.484 & 0.869 & 0.504 & 0.639 & 0.310 \\
\midrule
\multicolumn{6}{l}{\textit{Trained with reference trees}} \\
\quad DEPP-style $\to$ FastME & 0.481 & 0.864 & 0.498 & 0.630 & 0.334 \\
\quad Hunt \& Pedersen $\to$ FastME & 0.527 & 0.908 & 0.543 & 0.683 & 0.207 \\
\quad HComP-Net $\to$ FastME & 0.526 & 0.922 & 0.551 & 0.693 & 0.161 \\
\quad Phylo-NN $\to$ NJ & 0.555 & 0.934 & 0.566 & 0.711 & 0.125 \\
\midrule
\textit{Random tree} & 0.671 & 0.988 & 0.669 & 0.825 & 0.015 \\
\bottomrule
\end{tabular}

\end{table}

\begin{table}[t]
\centering
\caption{\textbf{Phylogenetic inference on held-out rove beetle subfamilies.} Mean over three splits, each with three seeds: Xantholininae (23 species), Staphylininae (147) and Paederinae (45). The published standard split is reported separately in \cref{tab:app_rove_standard}.}
\label{tab:rove}
\footnotesize
\setlength{\tabcolsep}{1.7pt}
\begin{tabular}{lccccc}
\toprule
Method & Quartet\,$\downarrow$ & nRF\,$\downarrow$ & nAS\,$\downarrow$ & CID\,$\downarrow$ & Genus\,$\uparrow$ \\
\midrule
\rowcolor{oursbg} \textbf{Synapo (ours)} & \textbf{0.270} & \textbf{0.491} & \textbf{0.216} & 0.595 & \textbf{0.655} \\
\midrule
\multicolumn{6}{l}{\textit{Foundation-model similarity}} \\
\quad DINOv3 $\to$ FastME & 0.504 & 0.567 & 0.367 & 0.740 & 0.571 \\
\quad CLIP $\to$ FastME & 0.350 & 0.555 & 0.298 & 0.646 & 0.500 \\
\quad BioCLIP\,2 $\to$ FastME & 0.365 & 0.558 & 0.288 & 0.642 & 0.571 \\
\midrule
\multicolumn{6}{l}{\textit{Characters without phylogenetic supervision}} \\
\quad PCA $\to$ CONTML & 0.462 & 0.598 & 0.400 & 0.727 & 0.357 \\
\quad $k$-means chars. $\to$ IQ-TREE & 0.400 & 0.549 & 0.307 & 0.670 & 0.512 \\
\quad VQ-VAE chars. $\to$ IQ-TREE & 0.408 & 0.555 & 0.298 & 0.682 & 0.500 \\
\midrule
\multicolumn{6}{l}{\textit{Trained with reference trees}} \\
\quad DEPP-style $\to$ FastME & 0.290 & 0.511 & 0.244 & \textbf{0.591} & 0.571 \\
\quad Hunt \& Pedersen $\to$ FastME & 0.502 & 0.602 & 0.451 & 0.749 & 0.286 \\
\quad HComP-Net $\to$ FastME & 0.475 & 0.600 & 0.389 & 0.724 & 0.405 \\
\quad Phylo-NN $\to$ NJ & 0.428 & 0.577 & 0.350 & 0.686 & 0.369 \\
\midrule
\textit{Random tree} & 0.660 & 0.691 & 0.701 & 0.910 & 0.000 \\
\bottomrule
\end{tabular}

\end{table}

\paragraph{Baselines.}
We compare pretrained-feature distances, character inference without phylogenetic supervision, and representations trained with reference trees.
For DINOv3, CLIP and BioCLIP\,2, we average regional features within species and concatenate regions into $\bar x_i$; FastME receives Euclidean distances $d_{ij}=\lVert\bar x_i-\bar x_j\rVert_2$.
For character-based inference, PCA supplies 32 continuous coordinates per region to CONTML's Brownian-motion model~\cite{felsenstein1973}.
The discrete baselines produce character states with $k$-means or VQ-VAE~\cite{vandenoord2017vqvae}.
The supervised group includes DEPP-style distances~\cite{jiang2023depp}, Hunt \& Pedersen~\cite{hunt2022rove}, HComP-Net~\cite{manogaran2025hcompnet} and Phylo-NN~\cite{elhamod2023phylonn}.
All methods use the same splits and tasks, and share frozen DINOv3 features where applicable.
For each of the ten methods, the main tables show the tree-building variant with the best mean rank across benchmarks.
\cref{app:baselines,app:results} describe all 29 variants and their inference tools.

\paragraph{Evaluation.}
Quartet error is the fraction of incorrect four-species relationships among those resolved by the reference tree.
We also report normalized Robinson--Foulds distance (nRF)~\cite{robinson1981}, alignment score (nAS)~\cite{nye2006} and clustering information distance (CID)~\cite{smith2020cid}.
Lower values are better for all four metrics.
Genus recovery measures how often genus-level groups are recovered in fish and beetles.
\cref{app:metrics} defines the metrics and the published Rove normalization.
We report mean performance over test tasks on Toy and Fish and over three splits and three seeds on Rove-Tree-11.

\subsection{Inference on unseen species groups}
\label{sec:q1}

\begin{table*}[t]
\centering
\caption{\textbf{Ablations of the learning and inference design on 30 held-out fish families.} Results are averaged over the same 105 test tasks. Small values show the change from the full model.}
\label{tab:ablation}
\small
\begin{tabular}{ll*{5}{l}}
\toprule
Part & Variant & Quartet\,$\downarrow$ & nRF\,$\downarrow$ & nAS\,$\downarrow$ & CID\,$\downarrow$ & Genus\,$\uparrow$ \\
\midrule
\rowcolor{oursbg} & \textbf{Synapo (full)} & \textbf{0.450} & \textbf{0.831} & \textbf{0.470} & \textbf{0.599} & \textbf{0.389} \\
\midrule
\multirow{3}{*}{Topology term} & w/o topology term & 0.469\deltaval{$+$0.019} & 0.856\deltaval{$+$0.025} & 0.495\deltaval{$+$0.025} & 0.629\deltaval{$+$0.030} & 0.328\deltaval{$-$0.061} \\
 & distance score instead of likelihood & 0.467\deltaval{$+$0.017} & 0.856\deltaval{$+$0.025} & 0.489\deltaval{$+$0.019} & 0.622\deltaval{$+$0.023} & 0.356\deltaval{$-$0.033} \\
 & topology term at layer 2 only & 0.460\deltaval{$+$0.010} & 0.854\deltaval{$+$0.023} & 0.493\deltaval{$+$0.023} & 0.624\deltaval{$+$0.025} & 0.322\deltaval{$-$0.067} \\
\midrule
\multirow{3}{*}{Machine} & w/o generative term & 0.462\deltaval{$+$0.012} & 0.854\deltaval{$+$0.023} & 0.484\deltaval{$+$0.014} & 0.617\deltaval{$+$0.018} & 0.362\deltaval{$-$0.027} \\
 & w/o joint training & 0.469\deltaval{$+$0.019} & 0.875\deltaval{$+$0.044} & 0.507\deltaval{$+$0.037} & 0.638\deltaval{$+$0.039} & 0.292\deltaval{$-$0.097} \\
 & w/o discriminant initialization & 0.476\deltaval{$+$0.026} & 0.868\deltaval{$+$0.037} & 0.504\deltaval{$+$0.034} & 0.639\deltaval{$+$0.040} & 0.313\deltaval{$-$0.076} \\
\midrule
Export & hard states instead of probabilities & 0.462\deltaval{$+$0.012} & 0.847\deltaval{$+$0.016} & 0.481\deltaval{$+$0.011} & 0.612\deltaval{$+$0.013} & 0.371\deltaval{$-$0.018} \\
\bottomrule
\end{tabular}

\end{table*}

\paragraph{Learning beyond visual similarity.}
Toy tests whether the model can infer relationships despite variation between specimens and the additional appearance shifts in S1.
\ours has lower mean error than all 29 baseline variants on all four tree metrics in both conditions (\cref{tab:toy}).
Using the same frozen image features, \ours achieves quartet error 0.181 versus 0.275 for $k$-means/IQ-TREE in S0, and 0.243 versus 0.311 in S1.
The advantage over unsupervised feature discretization holds in both the base condition and the condition with added ecological shifts.

\paragraph{Transfer to held-out fish families.}
\ours outperforms all 29 baseline variants on all four tree-distance metrics and genus recovery when transferring to held-out fish families (\cref{tab:fish,tab:app_full_real}).
Quartet error is 0.450 versus 0.479 for $k$-means/IQ-TREE, while genus recovery reaches 0.389 versus 0.340 for DEPP-style $\to$ NJ (\cref{tab:app_full_real}), the best baseline on that metric.
Using fixed continuous features with PCA--CONTML (Brownian) gives quartet error 0.533, compared with 0.450 for the learned-character pipeline.
Across Toy and Fish, \ours also has the lowest quartet error at each task size: 16, 32 and 64 species (\cref{tab:app_task_size}).

\paragraph{Transfer across beetle subfamilies.}
On Rove-Tree-11, \ours has the best mean quartet error, nRF, nAS and genus recovery across splits (\cref{tab:rove}).
DEPP/FastME has slightly lower CID, 0.591 versus 0.595.
Genus recovery is 65.5\%, compared with 57.1\% for the best baseline shown in the table.
On the published standard split, \ours achieves nRF$_{\mathrm{Rove}}$ 0.563 and nAS 0.135, compared with 0.86 and 0.33 for Phantom of the Elytra~\cite{phantom2025} (\cref{tab:app_rove_standard}).

\subsection{Ablations of model design}
\label{sec:q3}
We vary one design choice at a time and evaluate on the same 105 held-out fish tasks (\cref{tab:ablation}).
The remaining model and evaluation settings are shared across variants (\cref{app:ablation}).

\begin{table}[t]
\centering
\caption{\textbf{Linear decoding of generating traits.} Linear-probe balanced accuracy on held-out Toy clades, pooled over five worlds. Traits not targeted by the added shifts in S1 are evaluated as a full group (914 trait--world pairs) and as the top three per world by retention index (RI; 15 pairs), in each condition. Higher is better.}
\label{tab:trait_probe}
\footnotesize
\setlength{\tabcolsep}{3.8pt}
\begin{tabular}{lcccc}
\toprule
& \multicolumn{2}{c}{Without added shifts} & \multicolumn{2}{c}{Top 3 by RI} \\
\cmidrule(lr){2-3}\cmidrule(lr){4-5}
Method & S0 & S1 & S0 & S1 \\
\midrule
$k$-means & 0.406 & 0.407 & 0.440 & 0.441 \\
VQ-VAE & 0.434 & 0.429 & 0.463 & 0.491 \\
\rowcolor{oursbg}\textbf{Synapo} & \textbf{0.510} & \textbf{0.513} & \textbf{0.595} & \textbf{0.577} \\
\bottomrule
\end{tabular}
\end{table}

\begin{figure*}[t]
\centering
\includegraphics[width=\linewidth]{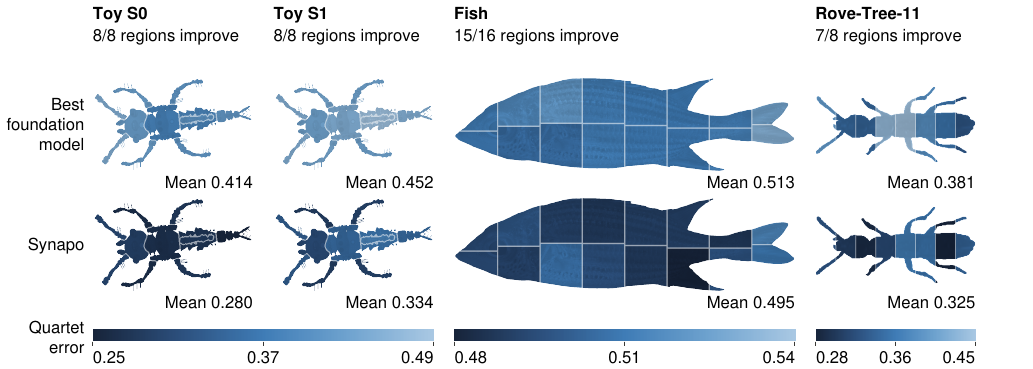}
\caption{\textbf{Phylogenetic inference from individual body regions.}
Each region is coloured by the quartet error of a tree inferred from that region alone (darker is lower). Top: the lowest error among DINOv3, CLIP and BioCLIP\,2 for each region; bottom: \ours. Regions: 8 body parts (toy); 8 segments $\times$ dorsal and ventral (fish, \emph{Neoniphon sammara}); 8 segments (Rove-Tree-11, \emph{Atrecus affinis}), into which the 32 segments of \ours are grouped.}
\label{fig:regions}
\end{figure*}

\paragraph{Learning from character likelihoods.}
We first test whether reference relationships improve the characters learned by the generative objective.
Removing the topology loss raises quartet error from 0.450 to 0.469.
Retaining quartet supervision but replacing character likelihoods with distance-based scores gives quartet error 0.467 and nRF 0.856, versus 0.831 for the full model.
Character-likelihood scoring therefore improves on distance-based supervision for the same task.

\paragraph{Joint generative and topology training.}
The generative term models the visual input while the topology term learns from relationships.
Removing the generative term raises quartet error to 0.462 and nRF to 0.854.
To separate initialization from subsequent training, we also evaluate the characters immediately after initialization and warm-up.
They give quartet error 0.469 and nRF 0.875, compared with 0.479 quartet error for $k$-means/IQ-TREE.
Joint training further reduces quartet error by 0.019.
Starting the first layer from random weights gives 0.476 after training, supporting the discriminant initialization.

\paragraph{Layerwise supervision.}
We compare supervision at both layers with topology supervision restricted to the final layer.
In the latter variant, the first layer learns from its generative objective alone.
This gives nRF 0.854 and genus recovery 0.322, compared with 0.831 and 0.389 when both layers learn from reference relationships.

\paragraph{Soft assignments at inference.}
We keep the trained representation fixed and replace each character's state weights with its most likely state.
Quartet error rises from 0.450 to 0.462, and all four tree errors increase.
Preserving the weights therefore gives the inference tool more useful input than committing to one state per character.

\begin{figure*}[t]
\centering
\includegraphics[width=0.82\linewidth]{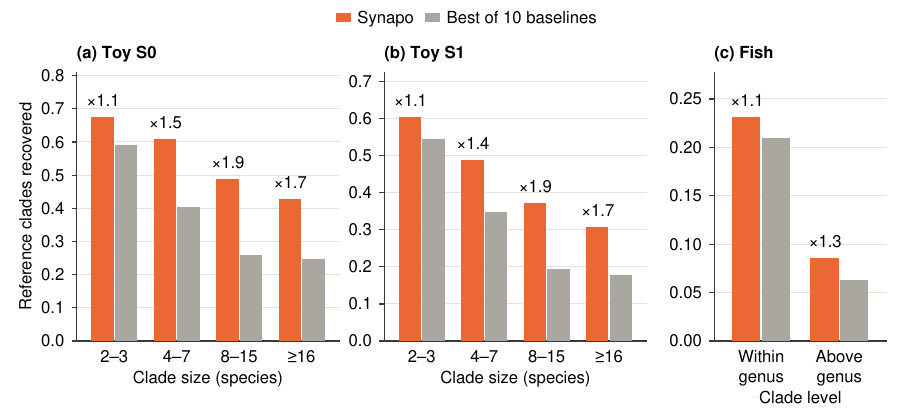}
\caption{\textbf{Recovery of reference clades.} Recovery by clade size (Toy) or taxonomic level (Fish). Each bin is compared with the best of the ten baselines shown in the main tables. Annotations give the recovery ratio; panels use different vertical scales.}
\label{fig:clades}
\end{figure*}

\begin{figure*}[t]
\centering
\includegraphics[width=0.93\linewidth]{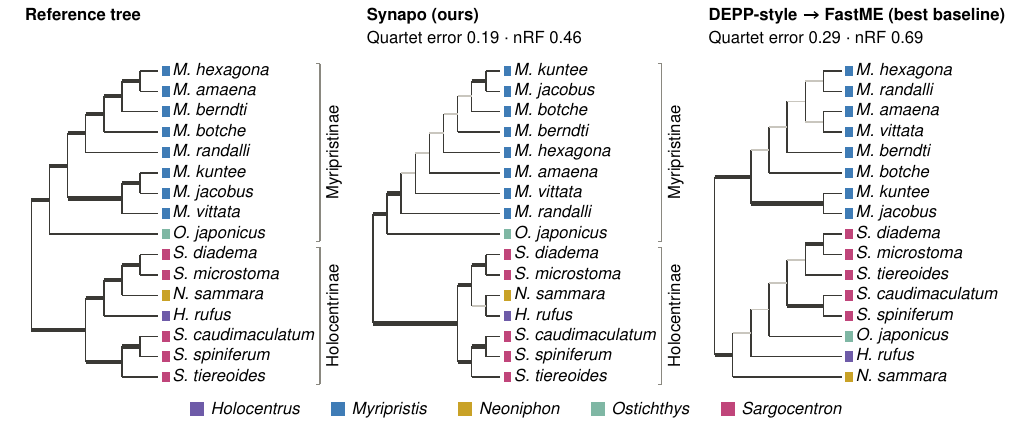}
\caption{\textbf{A selected held-out family: Holocentridae.} Branches are ordered by the number of descendant species. Dark branches mark reference clades; brackets mark recovered subfamilies. The 16-species task was selected by the largest nRF gain over the best of the ten baselines shown in the main tables, breaking ties by quartet error.}
\label{fig:case}
\end{figure*}

\subsection{Analysis of learned characters}
\label{sec:q2}

\paragraph{Linear decoding of generating traits.}
We measure how well the final representations encode the traits used to generate Toy images.
We freeze the representations used for tree inference and fit a linear classifier for each discrete simulator trait.
Its input is 128 standardized principal components from the corresponding body part.
Probes are fitted on training species and evaluated on held-out clades (\cref{app:trait_probes}).
Across traits not targeted by the added shifts in S1, probes on \ours outputs reach balanced accuracy 0.510 in S0 and 0.513 in S1, exceeding the better of $k$-means and VQ-VAE by 7.6 and 8.4 \mbox{percentage points} (\cref{tab:trait_probe}).
The gain also holds for the top-three traits ranked by retention index, a measure of how consistently their states follow the generating tree.
For continuous traits, \ours best predicts head and abdomen width, while VQ-VAE better predicts body slenderness (\cref{tab:probe_continuous}).

\paragraph{Performance across image regions.}
We infer a separate tree from each region to examine whether the gains are concentrated in a few parts of the image.
\ours has lower quartet error in 38 of 40 regions than the best of DINOv3, CLIP and BioCLIP\,2 for that region (\cref{fig:regions}).
On S0, mean regional error is 0.280, compared with 0.283 for the corresponding generating characters.
DINOv3 patch features include image context, so each regional representation combines local appearance with information from the rest of the image.
We also rank characters by the concentration of their state assignments, measured as entropy reduction from uniform weights.
Higher-ranked groups tend to have greater retention index on the reference trees across the four benchmark conditions (Appendix~\ref{app:reliability}).

\paragraph{Recovery of larger groups.}
Each training target concerns four species.
We test whether the learned characters also recover larger reference clades (\cref{fig:clades}).
The recovery ratio divides the fraction recovered by \ours by that of the best baseline for each group size or taxonomic level.
On Toy, the recovery ratio rises from about 1.1 for two- or three-species clades to 1.7--1.9 for clades with at least eight species.
In S1, recovery of clades with at least 16 species is 31\% versus 18\% for the strongest baseline in that bin.
On Fish, the ratio is 1.1 within genera and 1.3 above genera (0.085 versus 0.063).
In the selected Holocentridae example (\cref{fig:case}), \ours correctly recovers both subfamilies as clades, whereas the DEPP-style $\to$ FastME baseline fails to recover either.
Although each training target involves only four species, gains are greatest for clades of  more species.

\FloatBarrier
\section{Conclusion}
\label{sec:conclusion}
\ours learns visual characters for phylogenetic inference by combining topology-contrastive and generative learning.
Reference relationships supervise the character assignments, which RAxML-NG uses directly to infer trees for unseen species.
Experiments on synthetic organisms, fish and beetles show improved inference over image-based baselines, supported by ablations and feature analyses.
Our current implementation uses fixed image regions, yet the learned characters transfer across the evaluated species groups.
Adaptive region pooling offers a natural extension to images with more varied spatial layouts.

\clearpage
\pdfbookmark[1]{LLM Usage Statement}{usage}
\section*{LLM Usage Statement}
We used ChatGPT (OpenAI) during this work. For writing, it was used to edit the manuscript for grammar, clarity and organization, mainly in the Introduction, Experiments and Appendix. For code, it assisted with writing data-processing and plotting scripts, and with debugging the training and evaluation code; all generated code was reviewed and tested by the authors. It was not used to design the method or experiments, to generate or alter experimental data, or to draw conclusions. The authors verified all numerical values, citations and scientific claims and take full responsibility for the paper.

{
    \small
    \pdfbookmark[1]{References}{references}
    \bibliographystyle{ieeenat_fullname}
    \bibliography{main}
}
\onecolumn
\pdfbookmark[1]{Supplementary Material}{supplement}
\begin{center}
  {\Large\textbf{Synapo: Contrastive Character Learning\\for Image-Based Phylogenetic Inference}}\\[0.5em]
  {\Large Supplementary Material}\\[1.0em]
\end{center}
\noindent Citation numbers in this supplementary material refer to the reference list of the main paper.
\vspace{0.5em}
\raggedbottom
\makeatletter\setlength{\@fptop}{0pt}\setlength{\@fpsep}{16pt}\setlength{\@fpbot}{0pt plus 1fil}\makeatother
\appendix
\renewcommand{\thetable}{\Alph{section}\arabic{table}}
\renewcommand{\thefigure}{\Alph{section}\arabic{figure}}
\renewcommand{\thealgorithm}{\Alph{section}\arabic{algorithm}}
\makeatletter\@addtoreset{table}{section}\@addtoreset{figure}{section}\@addtoreset{algorithm}{section}\makeatother

\section{Method details}
\label{app:method}

\paragraph{Restricted Boltzmann machines.}
One RBM stack with $L=2$ layers is shared across image regions.
In each RBM, the visible units represent the input features and the hidden units form the learned representation.
We whiten the region features using the within-species covariance estimated from training species, with Ledoit--Wolf shrinkage~\cite{ledoit2004}, and then standardize each dimension.
The first layer has Gaussian visible units with unit variance and Bernoulli hidden units.
The second takes their activation probabilities as Bernoulli visible inputs and has linear hidden units with unit-variance Gaussian noise.

Let $v$ be the visible vector, $b$ its bias, and $W,c$ the current layer's weights and hidden biases.
Write the hidden preactivation as $\eta=c+W^{\top}v$.
The free energy $F(v)$ is the sum of a visible-unit term and a hidden-unit term.
The visible term is $\tfrac12\lVert v-b\rVert^2$ for Gaussian units and $-b^{\top}v$ for Bernoulli units.
The hidden term is $-\sum_j\mathrm{softplus}(\eta_j)$ for Bernoulli units and $-\tfrac12\lVert\eta\rVert^2+\tfrac12\lVert c\rVert^2$ for linear units.
Here $\mathrm{softplus}(t)=\log(1+e^t)$; layer indices are omitted in this paragraph.

We approximate the generative gradient with contrastive divergence using $k_{\mathrm{CD}}=1$ Gibbs step.
This compares a minibatch of observed inputs with visible states obtained from the RBM after a one-step Gibbs update.
The update uses the surrogate $\overline{F(v^+)}-\overline{F(v^-)}+\tfrac12\omega\lVert W\rVert^2$.
Here $v^+$ contains 256 observed inputs, and $v^-$ contains the mean visible states after one Gibbs step from sampled hidden states.
The overbar denotes the minibatch mean, and $\omega$ is the weight-decay coefficient.
We combine the two gradients in \cref{eq:objective} in one SGD step with momentum 0.9.
Learning rates are $10^{-3}$ and $10^{-4}$ for the first and second layers, respectively, with weight decay $\omega=10^{-4}$.

\paragraph{Initialization.}
The first-layer weights are initialized using discriminant directions computed from the species means~\cite{fisher1936}.
We omit the first $s$ directions when choosing these initial weights, with $s=16$ on Toy, 0 on Fish and 8 on Rove-Tree-11.
The second layer is initialized by contrastive-divergence warm-up, with early stopping based on reconstruction error on held-out observations.
The maximum warm-up lengths are 300, 30 and 3{,}000 epochs on Toy, Fish and Rove-Tree-11, respectively.

\paragraph{Character map.}
After initializing layer $\ell$, we center and scale the mean hidden activations of all training observations.
For each unit, one-dimensional $k$-means with $K=4$ gives the state centers $\mu_{jk}$ and within-state variance $\sigma_j^2$.
In \cref{eq:evidence}, $\nu_{ij}$ is the sampling variance of the mean activation for species $i$.
The outlier mixture weight is $\varepsilon=0.3$ on Toy and Rove-Tree-11 and $0.1$ on Fish.
Missing regions receive uniform weights across states.
The map's fitted statistics remain fixed during joint training of the layer.

\paragraph{Number of characters and states.}
The representation size is determined by the number of character columns and the number of states within each column.
For example, Fish uses $R=16$ regions and $J=256$ final-layer units, giving $RJ=4096$ character columns, each with four state weights.
The labels $1,\ldots,K$ index activation clusters, and the symmetric transition model treats each label in the same way.
The topology objective uses a $K$-state transition matrix~\cite{lewis2001}.
We set $K=4$ throughout, using the same compact state space and the implemented JC probabilistic-input interface for every dataset.

\paragraph{Discrete and continuous evolutionary likelihoods.}
A Brownian model for a continuous trait $x$ specifies
\begin{equation}
x_v\mid x_u \sim \mathcal N(x_u,\sigma^2 b_e),\qquad e=(u,v),
\label{eq:brownian}
\end{equation}
where $x_u$ and $x_v$ are trait values at the two ends of edge $e$, $b_e$ is the edge length, and $\sigma^2$ is the evolutionary variance per unit length~\cite{felsenstein1973}.
The variance of the trait change therefore grows with branch length.
The likelihood integrates over unobserved ancestral values.
Both this continuous model and the discrete model in \cref{eq:score} evaluate character observations on a candidate topology.
Our continuous baseline applies CONTML's restricted maximum-likelihood criterion to fixed 32-dimensional PCA features.

\paragraph{Quartet scores.}
At each step, we sample 64 quartets from each of four training tasks, using one randomly chosen image region.
We score each tree with the symmetric four-state Jukes--Cantor model, four gamma rate categories and a fixed shape parameter of 1~\cite{jukes1969,yang1994gamma}.
Final tree inference uses the JC$+\Gamma_4$ model family with the search settings given below.
For each candidate topology, we initialize its five branch lengths to 0.1 and fit them with 20 Newton iterations within fixed bounds.
This fitting step is performed separately for each candidate before its score is differentiated with respect to the character assignments.
The fitted lengths are held constant in that gradient calculation (\cref{eq:grad}).

We set the loss temperature and weight at the start of joint training.
For each quartet in the first batch, we subtract the lowest candidate-tree score from the highest.
The temperature $\tau$ is the median of these score ranges.
We then set $\lambda_\ell$ from the relative gradient magnitudes, so that $\lVert\lambda_\ell\nabla_W\mathcal L_{\mathrm{top}}\rVert=10\,\lVert\nabla_W\mathcal L_{\mathrm{gen}}\rVert$, averaged over a few batches.
Here $\nabla_W$ denotes differentiation with respect to the current layer's weight matrix.
The resulting temperature and loss weight stay fixed during joint training.

\paragraph{Gradient of the topology-contrastive loss.}
\label{app:gradient}
For a sampled quartet $S$, define the per-quartet cross-entropy $\ell_{\mathrm{top}}^{(\ell)}(S)=-\log P_\ell(T^\star)$, so that \cref{eq:loss} averages this quantity over quartets.
Let $r^T_{ij}(k)$ be the posterior probability of state $k$ for character $j$ at species $i$, given the character assignments, candidate tree $T$ and fitted branch lengths $b_T$.
Differentiating \cref{eq:score} with respect to the log state weight gives $\partial s_\ell(T)/\partial\log a_{ij}(k)=r^T_{ij}(k)/J$.
The softmax cross-entropy derivative then gives
\begin{equation}
\frac{\partial \ell_{\mathrm{top}}^{(\ell)}(S)}{\partial \log a_{ij}(k)} = \frac{1}{\tau J} \Big( \sum_{T \in \mathcal{T}(S)} P_\ell(T)\, r^{T}_{ij}(k)\,-\,r^{T^\star}_{ij}(k) \Big).
\label{eq:grad}
\end{equation}
The first term averages the posterior state probabilities over candidate trees using their softmax weights $P_\ell$.
The second is the posterior state probability under the reference tree.
Their difference supplies the gradient for the log state assignment.
Here $J$ is the number of characters at the current layer, $\tau$ is its fixed temperature, and $a_{ij}(k)$ is the normalized state weight from $Q_\ell$.
Backpropagation through the normalization and soft-assignment map converts this derivative into updates of the RBM parameters, with the fitted branch lengths held fixed.

\paragraph{Training schedule and selection.}
Each layer is trained for $N_{\mathrm{train}}=4{,}000$ joint steps.
We evaluate at step 0 and every $N_{\mathrm{val}}=500$ steps thereafter.
For each validation task, we use the soft assignments to compute expected state mismatches between species.
These pairwise distances are passed to neighbor joining to obtain a validation tree.
We retain the checkpoint with the lowest validation quartet error and freeze that layer before training the next.
Algorithm~\ref{alg:pbm} summarizes the procedure, and \cref{tab:app_hyper} lists settings selected on validation clades.
Here $g_{\mathrm{gen}}$ and $g_{\mathrm{top}}$ denote the generative and topology gradients.

\begin{algorithm}[!htb]
\caption{Training the phylogenetic Boltzmann machine}
\label{alg:pbm}
\small
\begin{algorithmic}[1]
\Require Training/validation images with species labels and reference trees; frozen encoder; $L$ layers; $N_{\mathrm{train}}$ steps per layer; validation interval $N_{\mathrm{val}}$; CD steps $k_{\mathrm{CD}}$
\Ensure Trained RBM stack, final map $Q_L$, fitted preprocessing
\State Extract region features; fit preprocessing on training data
\For{$\ell=1,\ldots,L$}
  \State Initialize layer $\ell$; freeze earlier layers
  \State Fit $Q_\ell$ and set $\tau,\lambda_\ell$ once (\cref{sec:pbm})
  \State Evaluate and save the initial validation checkpoint
  \For{$t=1,\ldots,N_{\mathrm{train}}$}
    \State Compute $g_{\mathrm{gen}}$ using CD-$k_{\mathrm{CD}}$ on a minibatch
    \State Sample resolved training quartets at one shared region; read their targets $T^\star$ from the training tree
    \State Obtain state weights $a$ via $Q_\ell$ (\cref{eq:evidence})
    \For{each sampled quartet $S$ and $T\in\mathcal{T}(S)$}
      \State Fit $b_T$; stop gradients through fitted lengths
      \State Compute the score $s_\ell(T)$ (\cref{eq:score})
    \EndFor
    \State Compute the mean quartet loss $\mathcal L_{\mathrm{top}}$ (\cref{eq:loss}); backpropagate through $Q_\ell$ to obtain $g_{\mathrm{top}}$
    \State Update $(W_\ell,c_\ell)$ by momentum SGD with $g_{\mathrm{gen}}+\lambda_\ell g_{\mathrm{top}}$
    \State Every $N_{\mathrm{val}}$ steps, evaluate validation quartet error and save the best checkpoint
  \EndFor
  \State Restore the best checkpoint; freeze layer $\ell$
\EndFor
\end{algorithmic}
\end{algorithm}

\begin{table}[!htb]
\centering
\caption{\textbf{Hyperparameters of \ours on toy, fish and Rove-Tree-11.} The encoder, quartet scorer, training schedule and tree search are shared; the input, regions, layer widths, initialization and outlier weight of the character map are set per dataset.}
\label{tab:app_hyper}
\footnotesize
\setlength{\tabcolsep}{4.8pt}
\begin{tabular}{llccc}
\toprule
 & Hyperparameter & Toy & Fish & Rove-Tree-11 \\
\midrule
\multirow{3}{*}{Features} & Encoder & \multicolumn{3}{c}{DINOv3 ViT-H+/16, frozen, last-layer patch features (1280 dimensions)} \\
 & Input & $512 \times 512$ & short side 512 & short side 512 \\
 & Regions & 8 body parts & 8 segments $\times$ dorsal, ventral & 32 segments \\
\midrule
\multirow{6}{*}{Machine} & Stack depth $L$ & \multicolumn{3}{c}{2} \\
 & Layer 1 (Gaussian visible, Bernoulli hidden) & 1024 units & 512 units & 256 units \\
 & Layer 2 (Bernoulli visible, linear hidden) & 256 units & 256 units & 80 units \\
 & Layer 1 initialization & \multicolumn{3}{c}{discriminant directions of species means} \\
 & \quad skipped leading directions $s$ & 16 & 0 & 8 \\
 & Layer 2 warm-up (CD-1, patience 4) & $\le 300$ epochs & $\le 30$ epochs & $\le 3{,}000$ epochs \\
\midrule
\multirow{2}{*}{Character map} & States $K$ & \multicolumn{3}{c}{4} \\
 & Outlier weight $\varepsilon$ & 0.3 & 0.1 & 0.3 \\
\midrule
\multirow{3}{*}{Quartet scorer} & Substitution model & \multicolumn{3}{c}{JC with four gamma rate categories, shape 1} \\
 & Branch lengths & \multicolumn{3}{c}{20 Newton iterations from 0.1, then fixed} \\
 & Topology batch & \multicolumn{3}{c}{4 training tasks $\times$ 64 resolved quartets, one random region} \\
\midrule
\multirow{7}{*}{Training} & Initial gradient ratio $\lVert\lambda_\ell \nabla \mathcal{L}_{\mathrm{top}}\rVert / \lVert\nabla \mathcal{L}_{\mathrm{gen}}\rVert$ & \multicolumn{3}{c}{10 at both layers} \\
 & Temperature $\tau$ & \multicolumn{3}{c}{median score range of the three topologies on the first batch} \\
 & Optimizer & \multicolumn{3}{c}{SGD, momentum 0.9, weight decay $10^{-4}$, batch 256} \\
 & Learning rate & \multicolumn{3}{c}{$10^{-3}$ (layer 1), $10^{-4}$ (layer 2)} \\
 & CD Gibbs steps $k_{\mathrm{CD}}$ & \multicolumn{3}{c}{1} \\
 & Joint steps per layer $N_{\mathrm{train}}$ & \multicolumn{3}{c}{4{,}000} \\
 & Validation interval $N_{\mathrm{val}}$ & \multicolumn{3}{c}{500 steps} \\
\midrule
Export & Tree search & \multicolumn{3}{c}{RAxML-NG, JC$+\Gamma_4$, \texttt{--prob-msa on}, 10 parsimony and 10 random starting trees} \\
\bottomrule
\end{tabular}
\end{table}

\paragraph{Tree search and compute.}
We provide the state weights to RAxML-NG as a probabilistic alignment (\texttt{--prob-msa on}) and use the JC$+\Gamma_4$ model family.
Search starts from 10 parsimony and 10 random trees for test tasks, or 5 of each for validation tasks.
Training runs on one NVIDIA RTX A5000 GPU (24\,GB) with two AMD EPYC 7282 CPUs (16 cores each).
On Fish, one fold takes about 45 minutes for the first layer and 20 minutes for the second.

\section{Datasets}
\label{app:data}

\subsection{Toy organisms}
\label{app:toy}
\begin{figure}[!htb]
\centering
\includegraphics[width=\linewidth]{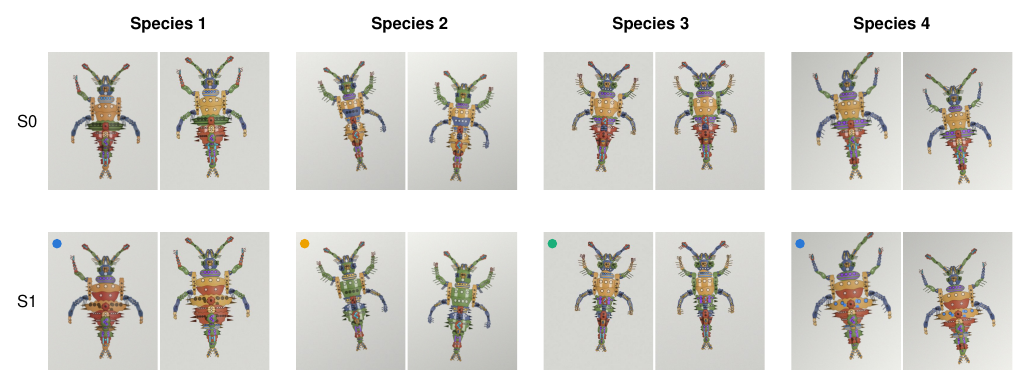}
\caption{\textbf{Synthetic specimens under the two trait models.} Two specimens of each of four species from one test clade of world 1, under the base model (S0) and with added ecological shifts (S1). Individuals vary in pose, lighting and small traits. In S1, ecological regime (dot colour) affects the abdomen, thorax, tail and crest; species 1 and 4 share a regime.}
\label{fig:app_toy_examples}
\end{figure}

\begin{figure}[!htb]
\centering
\includegraphics[width=\linewidth]{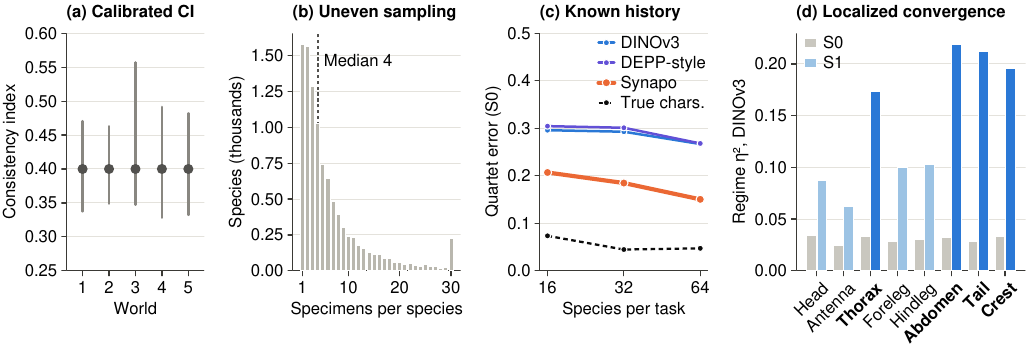}
\caption{\textbf{Properties of the synthetic benchmark.} (a) Consistency index of random 64-species subsets on the generating tree (mean, 5 to 95\% range). (b) Specimens per species, pooled over worlds. (c) Quartet error by task size in S0, including inference from the generating characters as a reference. (d) DINOv3 feature variance explained by ecological regime for each body part; bold labels identify parts subject to ecological shifts.}
\label{fig:app_toy_stats}
\end{figure}

The generator is inspired by the artificial organisms of Camin and Sokal~\cite{camin1965}.
All methods use the same generated worlds and specimens.
\begin{itemize}[leftmargin=*,itemsep=1pt]
  \item \textbf{Worlds and trees.} We generate five independent worlds. Each has a birth--death tree with branching rate $\lambda=1$ and extinction rate $\mu=0.5$, conditioned on 2{,}000 surviving species~\cite{sukumaran2010dendropy}. We remove extinct lineages before generating observations.
  \item \textbf{Clades and splits.} We take maximal subtrees containing 64 to 200 species as clades and sort them by crown age, the age of their most recent common ancestor. We assign them in order to training, validation and test sets in an approximate 3:1:1 ratio (\cref{tab:app_toy}). Species outside these clades enter the training pool. Each validation and test clade yields three randomly sampled tasks at each size (16, 32 and 64 species), giving 126 test tasks per condition.
  \item \textbf{Characters.} Each organism has eight body parts: head, antenna, thorax, foreleg, hindleg, abdomen, tail and crest. Each part has four sub-units with eight attributes: shape, colour, pattern, pattern colour, size, appendage, count and edge. This defines 256 discrete characters with two to four states; paired structures share a character. Four continuous traits---body elongation, appendage length, head width and abdomen width---evolve by Brownian motion.
  \item \textbf{Evolution.} Characters evolve independently under the symmetric Mk model with gamma-distributed rates ($\alpha=1$)~\cite{lewis2001}. We calibrate the global rate to give a mean consistency index~\cite{kluge1969} of 0.40 over 200 random subsets of 64 species.
  \item \textbf{Ecological trait shifts.} In S1, three ecological regimes evolve on the same tree. With probability 0.9, six visible traits take the state favored by the current regime: abdomen colour (4 characters), abdomen pattern (4), thorax colour (3), tail shape (3), crest shape (3) and body elongation. S0 and S1 share the tree, initially evolved characters and specimen parameters. The additional shifts in S1 make the selected traits depend on ecological regime as well as the original evolutionary process. The base process also allows the same state to arise independently in different lineages, a pattern called homoplasy.
  \item \textbf{Specimens.} The number of specimens per species follows a log-normal distribution with median 4, truncated to the range 1--30. Individuals vary in continuous traits (about 3\%), hue and lightness. A character changes state with probability 2\%, and an antenna or leg is missing with probability 3\%. We render each specimen from above at $512\times512$, with masks for its eight parts. Image variation includes rotation ($\pm10^\circ$), scaling and translation ($\pm5\%$), a lighting gradient, mild blur and JPEG compression.
\end{itemize}
\cref{tab:app_toy} summarizes the five worlds, \cref{fig:app_toy_examples} shows example specimens, and \cref{fig:app_toy_stats} summarizes benchmark properties.
Using the generating characters for inference gives quartet error 0.055 in S0; the error from DINOv3 similarity is 5.2 times larger.
Adding ecological shifts increases DINOv3 quartet error from 0.285 in S0 to 0.394 in S1.
For affected body parts, ecological regime explains 17 to 22\% of DINOv3 feature variance in S1, compared with 3\% in S0 (\cref{fig:app_toy_stats}d).
Clade-level permutation tests find no detectable association between ecological regime and data split ($p=0.50$ to 1.00).

\begin{table}[!htb]
\centering
\caption{\textbf{Statistics of the five synthetic worlds.} The two conditions share trees, clade assignments and specimen counts; S1 additionally applies ecological trait shifts.}
\label{tab:app_toy}
\footnotesize
\begin{tabular}{lccccc}
\toprule
World & 1 & 2 & 3 & 4 & 5 \\
\midrule
Species & 2,000 & 2,000 & 2,000 & 2,000 & 2,000 \\
Training species & 1,416 & 1,379 & 1,209 & 1,259 & 1,390 \\
Clades (train / val. / test) & 8/2/3 & 9/3/3 & 7/3/3 & 10/4/3 & 8/2/2 \\
Test tasks & 27 & 27 & 27 & 27 & 18 \\
Specimen images & 12,966 & 12,361 & 12,129 & 13,094 & 12,946 \\
Tree height & 11.3 & 14.2 & 13.2 & 16.3 & 13.3 \\
Mean CI (5--95\%) & 0.40 (0.34--0.47) & 0.40 (0.35--0.46) & 0.40 (0.35--0.56) & 0.40 (0.33--0.49) & 0.40 (0.33--0.48) \\
Species per regime (S1) & 555/611/834 & 816/632/552 & 547/866/587 & 662/826/512 & 889/524/587 \\
\bottomrule
\end{tabular}

\end{table}

\subsection{Fish}
We match Fish-Vista species labels~\cite{mehrab2025fishvista} to the molecular Fish Tree of Life~\cite{rabosky2018,chang2019fishtree} using Open Tree of Life identifiers~\cite{hinchliff2015otol}.
The matched dataset contains 2{,}512 species, 60{,}655 images, 63 orders and 286 families.
Its reference tree is the subtree containing the matched species.

We select 30 families that each form a clade in the reference tree and contain at least 16 matched species.
These families are held out as whole groups in a five-fold rotation.
In fold $k$, families assigned to $k$ are used for testing and those assigned to $k+1$ for validation; the remaining species are used for training (1{,}823 to 2{,}065 per fold).
For a given task size, a family with at least 1.5 times that many species yields three random tasks; otherwise, it yields one task if enough species are available.
This produces 66, 30 and 9 test tasks with 16, 32 and 64 species, respectively.

Each photograph is rotated so that the body is horizontal and the head points left.
We divide the foreground into 8 segments along the body axis.
Each segment is split into upper (dorsal) and lower (ventral) regions at the mean height of its foreground pixels.

\subsection{Rove-Tree-11}
The reference tree contains 215 species and 64 internal nodes.
Many genera have unresolved internal relationships, so several branches meet at a single node.
Quartet evaluation uses the groups of four species for which the reference specifies one of the three binary structures.
The published standard split trains on Staphylininae (147 species), validates on Paederinae (45) and tests on Xantholininae (23)~\cite{hunt2022rove,phantom2025}.
The other two splits test on Staphylininae after training on Paederinae, or test on Paederinae after training on Staphylininae; both validate on Xantholininae.
Each test task contains the entire held-out subfamily.
Specimens cropped from the same tray photograph count as one observation.
For the regional comparison in \cref{fig:regions}, we group the \ours characters into the same 8 segments.

\section{Baselines}
\label{app:baselines}
\begin{itemize}[leftmargin=*,itemsep=1pt]
  \item \textbf{Similarity trees.} We extract region features with DINOv3 ViT-H+/16, CLIP ViT-L/14~\cite{radford2021clip} and BioCLIP\,2 ViT-L/14~\cite{gu2025bioclip2}. After averaging within each species and concatenating regions, we compute Euclidean distances and infer trees with NJ~\cite{saitou1987nj}, FastME~\cite{lefort2015fastme} or UPGMA. We also evaluate image-level embeddings with NJ.
  \item \textbf{Character-based inference.} The PCA--CONTML (Brownian) baseline reduces DINOv3 region features to 32 dimensions with PCA and uses CONTML's restricted maximum-likelihood criterion for continuous characters under Brownian motion~\cite{felsenstein1973}. Others produce 128 four-state characters per region, using one-dimensional $k$-means on principal components or a regional VQ-VAE~\cite{vandenoord2017vqvae}. These characters are used by RAxML-NG with the same search settings as \ours (JC$+\Gamma_4$, 10 parsimony and 10 random starting trees), or by IQ-TREE~\cite{minh2020iqtree2} under MK$+$G4.
  \item \textbf{DEPP-style distances.} A linear map of DINOv3 region features is trained so that embedding distances match the square root of the edge count between training species~\cite{jiang2023depp}. Training stops early based on validation tasks. NJ or FastME then infers the tree.
  \item \textbf{Hunt \& Pedersen.} We use the authors' code with ResNet50, triplet loss, distance-weighted sampling~\cite{wu2017sampling,roth2020dml} and 150 epochs. Checkpoints are selected by validation recall. Retraining on the standard split gives alignment score 0.390 with FastME, compared with the published $0.39\pm0.07$.
  \item \textbf{HComP-Net.} We use the authors' code and settings~\cite{manogaran2025hcompnet}, with two adjustments to the loss calculation. NJ or FastME infers trees from either internal-node prototype scores or backbone features.
  \item \textbf{Phylo-NN.} We use the authors' code and unseen-species configuration~\cite{elhamod2023phylonn} with the official ImageNet VQGAN~\cite{esser2021vqgan}. Species distances are computed from their code frequencies using Jensen--Shannon distance.
  \item \textbf{Phantom of the Elytra}~\cite{phantom2025} trains the Hunt \& Pedersen network on beetle masks. We compare with its published results on the standard Rove-Tree-11 split.
  \item \textbf{Reference analyses.} We evaluate random trees and, on Toy, trees inferred by RAxML-NG under JC$+\Gamma_4$ from the generating characters.
\end{itemize}

For the foundation-model similarity baselines, let $x_{ip}^{(m)}$ denote the regional feature of image $m$ from species $i$.
The distance passed to FastME or NJ is
\begin{equation}
\bar x_i=\operatorname{concat}_{p=1}^{R}\left(\frac{1}{M_i}\sum_{m=1}^{M_i}x_{ip}^{(m)}\right),
\qquad d_{ij}=\lVert\bar x_i-\bar x_j\rVert_2.
\label{eq:fastme_distance}
\end{equation}
Here $M_i$ is the number of photographs of species $i$, and $R$ is the number of regions.
The concatenation produces one vector per species before the Euclidean distances are computed.
For DEPP-style comparisons, the same inference tools receive distances from the learned linear representation.

\section{Metrics}
\label{app:metrics}
\paragraph{Quartet error.}
For each group of four species with a resolved reference relationship, we compare the inferred and reference structures.
Quartet error is the fraction of these comparisons that disagree.

\paragraph{Tree distances.}
Removing an internal edge divides the leaves into two groups, called a split or bipartition.
Robinson--Foulds distance counts the splits present in one tree but absent from the other.
For $n$ species, nRF divides this distance by its maximum $2(n-3)$.
The published Rove-Tree-11 normalization, nRF$_\mathrm{Rove}$, uses the total number of splits in the two trees as its denominator.
It gives larger normalized values when the reference contains unresolved branches, also called polytomies.
The alignment score nAS matches internal-node bipartitions and averages their alignment costs, following the Rove-Tree-11 criterion~\cite{nye2006,hunt2022rove}.
CID measures differences in the grouping information represented by the two trees~\cite{smith2020cid}; we divide it by the sum of their clustering information.

\paragraph{Genus recovery.}
A genus is eligible if it contains at least two species in the task and forms a clade in the reference tree.
It is recovered when those species also form a clade in the inferred tree.
We pool recovered and eligible genus counts across tasks and report their ratio.

\section{Ablation details}
\label{app:ablation}
Each ablation in \cref{tab:ablation} changes one training or inference choice and retains the remaining full-model settings.

\paragraph{Topology supervision.}
\emph{w/o topology term} trains both layers with the generative objective alone.
In \emph{topology term at layer 2 only}, the first layer uses the generative objective and the second receives both losses.
\emph{distance score instead of likelihood} keeps the reference quartet targets and uses distances between species to score the three candidates.

\paragraph{Training and initialization.}
\emph{w/o generative term} trains both layers with the topology loss alone.
\emph{w/o joint training} evaluates the characters immediately after initialization and warm-up.
\emph{w/o discriminant initialization} starts the first layer from random weights and then runs the training procedure.

\paragraph{Output assignments.}
\emph{hard states instead of probabilities} keeps the trained representation fixed and provides the most probable state of each character to the inference tool.

\section{Probing the generating traits}
\label{app:trait_probes}
The Toy generator provides 256 discrete attributes of eight body parts and four continuous traits (\cref{app:toy}).
We use these annotations as targets for probes fitted to the Synapo, $k$-means and VQ-VAE representations.
A probe predicts a simulator trait from a fixed representation, measuring how accessible that trait information is to the chosen predictor.
We use the same representation checkpoints as in tree inference.
Probe fitting and hyperparameter selection use training species, with evaluation on the held-out test clades.
Each world contains 1{,}209--1{,}416 training species and 335--394 test species.

\paragraph{Probe inputs.}
Synapo supplies species-level character-state probabilities, while $k$-means and VQ-VAE supply one-hot state vectors.
For each body part, we center the representation on training species, retain its first 128 principal components, and scale each component to unit variance.
Components with near-zero variance are set to zero.
The fitted transforms are then applied to the test species.
A discrete-trait probe uses the processed representation of the body part associated with that trait.

\paragraph{Linear classification and regression.}
For each discrete trait, we fit a multinomial logistic regression with inverse-frequency class weights and penalty $\lambda\lVert W\rVert^2$, where $W$ contains the probe coefficients.
The class weights account for differences in the number of training species in each state.
Probe weights start at zero and are optimized by L-BFGS for at most 300 iterations, with history size 20 and a strong-Wolfe line search.
For each continuous trait, we concatenate the eight processed part representations into a 1{,}024-dimensional vector and fit a ridge regression.
Its inputs and targets are centered on training species.
The penalty is $\lambda n\lVert B\rVert^2$, where $B$ contains the regression coefficients and $n$ is the number of training species.

\paragraph{Probe selection.}
For each trait, we select $\lambda\in\{10^{-4},10^{-3},10^{-2},10^{-1},1\}$ by five-fold cross-validation within the training species.
Classification uses balanced accuracy and regression uses $R^2$ as the selection criterion.
We then refit the probe with the selected penalty on all training species and evaluate it on the held-out clades.
All methods and traits share one random five-fold partition per world, generated with seed 0.

\paragraph{Trait groups and aggregation.}
We score discrete traits with at least two observed states, each represented by at least ten training and ten test species.
Balanced accuracy is the mean recall across states.
We define the trait groups by the generator's ecological-shift mechanism.
\emph{Without added shifts} contains traits that follow the base evolutionary process in both S0 and S1.
\emph{Targeted by shifts} contains the traits selected for additional shifts in S1; the corresponding S0 results evaluate the same attributes under the base process.
Within the first group, we stratify traits by retention index (RI)~\cite{farris1989} on the known generating tree:
\[
\mathrm{RI}=\frac{g-s}{g-m},
\]
where $s$ is the minimum number of state changes needed to explain the observed trait on the tree.
The lower bound $m$ is the number of observed states minus one; the upper bound $g$ is the number of species minus the count of the most frequent state.
RI expresses tree consistency relative to these bounds.
We compute the minimum with Fitch scoring, applying Hartigan's rule at nodes with more than two child branches.
The grouping uses the simulator's true trait values and complete tree of 2{,}000 species, giving the same evaluation groups for all representation methods.
We select the top-three and top-decile groups separately in each world.
For discrete traits, one score corresponds to one trait in one world; the reported mean pools these trait--world scores over five worlds.
For each continuous trait, we average its test $R^2$ over worlds.

\begin{table}[!htb]
\centering\small
\caption{\textbf{Linear decoding of all discrete-trait groups.} Balanced accuracy on test species, pooled over five worlds. Counts are trait--world pairs in S0/S1; higher is better. The 0.318 average chance accuracy applies to the group without added shifts.}
\label{tab:probe_full}
\setlength{\tabcolsep}{6pt}
\begin{tabular}{lrcccccc}
\toprule
& & \multicolumn{3}{c}{Toy S0} & \multicolumn{3}{c}{Toy S1} \\
\cmidrule(lr){3-5}\cmidrule(lr){6-8}
Trait group & Count & Synapo & $k$-means & VQ-VAE & Synapo & $k$-means & VQ-VAE \\
\midrule
Top 3 by RI & 15/15 & \textbf{0.595} & 0.440 & 0.463 & \textbf{0.577} & 0.441 & 0.491 \\
Top 10\% by RI & 88/88 & \textbf{0.530} & 0.403 & 0.448 & \textbf{0.533} & 0.421 & 0.459 \\
Without added shifts & 914/914 & \textbf{0.510} & 0.406 & 0.434 & \textbf{0.513} & 0.407 & 0.429 \\
Targeted by shifts & 49/85 & \textbf{0.470} & 0.351 & 0.384 & \textbf{0.727} & 0.577 & 0.708 \\
\bottomrule
\end{tabular}
\end{table}

\paragraph{Consistency across worlds.}
\Cref{tab:probe_worlds} reports the number of worlds in which Synapo has higher mean balanced accuracy than each baseline.
For traits without added shifts, Synapo exceeds each baseline in all five worlds under both conditions.

\begin{table}[!htb]
\centering\small
\caption{\textbf{Consistency of linear-probe comparisons across worlds.} Number of worlds in which Synapo has higher mean balanced accuracy than each baseline.}
\label{tab:probe_worlds}
\begin{tabular}{lcccc}
\toprule
& \multicolumn{2}{c}{Toy S0} & \multicolumn{2}{c}{Toy S1} \\
\cmidrule(lr){2-3}\cmidrule(lr){4-5}
Trait group & vs. $k$-means & vs. VQ-VAE & vs. $k$-means & vs. VQ-VAE \\
\midrule
Top 3 by RI & 5/5 & 5/5 & 5/5 & 4/5 \\
Top 10\% by RI & 5/5 & 5/5 & 5/5 & 5/5 \\
Without added shifts & 5/5 & 5/5 & 5/5 & 5/5 \\
Targeted by shifts & 5/5 & 4/5 & 5/5 & 4/5 \\
\bottomrule
\end{tabular}
\end{table}

\paragraph{Continuous traits.}
Synapo gives the highest mean $R^2$ for head and abdomen width, exceeding both baselines in every world under both conditions (\cref{tab:probe_continuous}).
The appendage-length means are similar for Synapo and VQ-VAE, with mixed outcomes across worlds.
VQ-VAE yields higher mean $R^2$ for body slenderness in both conditions, particularly in S1, where ecological forcing also affects this trait.

\begin{table}[!htb]
\centering\small
\caption{\textbf{Continuous-trait recovery by ridge regression.} Test $R^2$ averaged over five worlds. Higher is better.}
\label{tab:probe_continuous}
\begin{tabular}{lcccccc}
\toprule
& \multicolumn{3}{c}{Toy S0} & \multicolumn{3}{c}{Toy S1} \\
\cmidrule(lr){2-4}\cmidrule(lr){5-7}
Trait & Synapo & $k$-means & VQ-VAE & Synapo & $k$-means & VQ-VAE \\
\midrule
Body slenderness & 0.611 & 0.398 & \textbf{0.654} & 0.724 & 0.645 & \textbf{0.844} \\
Appendage length & 0.700 & 0.461 & \textbf{0.712} & \textbf{0.706} & 0.462 & 0.697 \\
Head width & \textbf{0.517} & 0.227 & 0.347 & \textbf{0.550} & 0.240 & 0.369 \\
Abdomen width & \textbf{0.455} & 0.157 & 0.332 & \textbf{0.502} & 0.196 & 0.369 \\
\bottomrule
\end{tabular}
\end{table}

\begin{table}[!htb]
\centering\small
\caption{\textbf{Consistency of continuous-trait comparisons across worlds.} Number of worlds in which Synapo has higher test $R^2$ than each baseline.}
\label{tab:probe_continuous_worlds}
\begin{tabular}{lcccc}
\toprule
& \multicolumn{2}{c}{Toy S0} & \multicolumn{2}{c}{Toy S1} \\
\cmidrule(lr){2-3}\cmidrule(lr){4-5}
Trait & vs. $k$-means & vs. VQ-VAE & vs. $k$-means & vs. VQ-VAE \\
\midrule
Body slenderness & 5/5 & 2/5 & 4/5 & 0/5 \\
Appendage length & 5/5 & 2/5 & 5/5 & 2/5 \\
Head width & 5/5 & 5/5 & 5/5 & 5/5 \\
Abdomen width & 5/5 & 5/5 & 5/5 & 5/5 \\
\bottomrule
\end{tabular}
\end{table}

\paragraph{A nonlinear probe.}
We also fit one MLP per discrete trait using the same inputs and class-weighted cross-entropy.
Each MLP has a hidden layer of 256 ReLU units followed by a softmax output.
Weights are initialized from $\mathcal{N}(0,1/\mathrm{fan\mbox{-}in})$, where fan-in is the number of inputs to a unit; biases are zero and the initialization seed is 0.
We use full-batch AdamW for 500 steps with learning rate $10^{-3}$, $\beta=(0.9,0.999)$ and weight decay 0.01.
The same configuration is used for every trait.
The method ranking in every trait group and both conditions agrees with the linear-probe comparison (\cref{tab:probe_mlp}).
All probes take about six minutes per world and condition on one NVIDIA RTX PRO 6000 GPU.

\begin{table}[!htb]
\centering\small
\caption{\textbf{Discrete-trait recovery with an MLP probe.} Balanced accuracy on test species, pooled over five worlds. The trait groups and counts match \cref{tab:probe_full}. Higher is better.}
\label{tab:probe_mlp}
\begin{tabular}{lcccccc}
\toprule
& \multicolumn{3}{c}{Toy S0} & \multicolumn{3}{c}{Toy S1} \\
\cmidrule(lr){2-4}\cmidrule(lr){5-7}
Trait group & Synapo & $k$-means & VQ-VAE & Synapo & $k$-means & VQ-VAE \\
\midrule
Top 3 by RI & \textbf{0.595} & 0.445 & 0.451 & \textbf{0.563} & 0.438 & 0.474 \\
Top 10\% by RI & \textbf{0.519} & 0.405 & 0.432 & \textbf{0.521} & 0.407 & 0.438 \\
Without added shifts & \textbf{0.494} & 0.385 & 0.406 & \textbf{0.498} & 0.382 & 0.402 \\
Targeted by shifts & \textbf{0.442} & 0.322 & 0.340 & \textbf{0.743} & 0.571 & 0.676 \\
\bottomrule
\end{tabular}
\end{table}

\FloatBarrier
\begin{samepage}
\subsection{Character information and tree consistency}
\label{app:reliability}
We examine whether characters with more concentrated state assignments are more consistent with the reference tree.
For character $j$ of a test clade with $n$ species, we measure the information in its evidence as the average reduction in entropy relative to a uniform distribution over the $K$ states:
\begin{equation}
I_j = \frac{1}{n}\sum_{i=1}^{n}\Big(\log_2 K + \sum_{k=1}^{K} a_{ij}(k)\log_2 a_{ij}(k)\Big).
\label{eq:information}
\end{equation}
Here $a_{ij}(k)$ is the normalized state weight from \cref{eq:evidence}, and $0\log_2 0=0$.
The score is measured in bits, with $0\leq I_j\leq\log_2 K$.
Uniform state weights contribute zero, including those assigned to a missing image region.
The score approaches $\log_2 K$ when each species' assignment concentrates on a single state.
We compute it directly from the model's assignments.
\end{samepage}

\begin{figure}[!htb]
\centering
\includegraphics[width=0.473\linewidth]{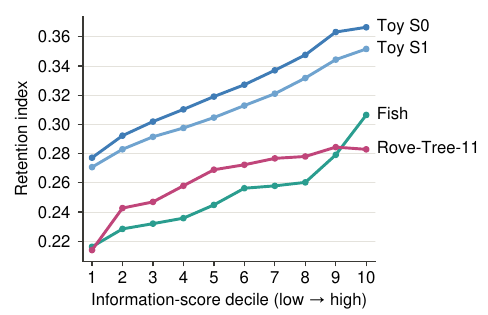}
\caption{\textbf{Character information and reference-tree consistency.} Characters with $G_j>M_j$ are pooled across test clades and runs within each benchmark, then sorted into deciles by their entropy-reduction score $I_j$. Each point reports the group's ensemble retention index on the reference trees.}
\label{fig:app_reliability}
\end{figure}

To evaluate tree consistency, we assign each species the most probable state of character $j$ and compute its parsimony length $S_j$: the minimum number of state changes needed on the reference tree.
Its lower bound $M_j$ is the number of observed states minus one, and its upper bound $G_j$ is the number of species minus the count of the most frequent state.
Within each benchmark, we pool the characters satisfying $G_j>M_j$ across all test clades and runs.
This condition gives each retained character a positive range $G_j-M_j$ for measuring tree consistency.
We rank these characters by $I_j$ and divide the ranking into ten groups, or deciles.
For each decile $\mathcal D$, we report the ensemble retention index~\cite{farris1989},
\begin{equation}
\operatorname{RI}(\mathcal D)
=\frac{\sum_{j\in\mathcal D}(G_j-S_j)}{\sum_{j\in\mathcal D}(G_j-M_j)}.
\label{eq:ensemble_ri}
\end{equation}
The numerator adds the reduction in state changes relative to each character's upper bound, and the denominator adds the available ranges.
Character assignments determine the ranking; the reference trees provide the separate consistency evaluation (\cref{fig:app_reliability}).

Spearman correlations across the deciles range from 0.99 to 1.00 over the four benchmark conditions.
From the lower half of the ranking to the top decile, retention index rises from 0.301 to 0.367 on Toy S0, 0.290 to 0.352 on Toy S1, 0.233 to 0.306 on Fish and 0.247 to 0.283 on Rove-Tree-11.

\FloatBarrier
\section{Full results}
\label{app:results}
On held-out fish families, \ours achieves quartet error 0.450 compared with 0.479 for the strongest baseline.
It also has the best nRF, nAS, CID and genus recovery across the evaluated variants (\cref{tab:app_full_real}).
\cref{tab:app_rove_standard} compares results on the standard Rove-Tree-11 split with published methods.
\cref{tab:app_task_size} reports quartet error by task size, and \cref{tab:app_full_toy,tab:app_full_real} report all 29 baseline variants.
\cref{tab:app_rove_splits} gives results for each Rove-Tree-11 split.

\begin{table}[!htb]
\footnotesize
\begin{minipage}[t]{0.43\linewidth}
\centering
\caption{\textbf{Rove-Tree-11, standard split.} Training: Staphylininae; validation: Paederinae; testing: Xantholininae (23 species). This is the split with published comparisons. nRF$_\mathrm{Rove}$ uses the benchmark's normalization. We report both our retraining of Hunt \& Pedersen and their published result; Phantom of the Elytra is reported as published.}
\label{tab:app_rove_standard}
\setlength{\tabcolsep}{3pt}
\resizebox{\linewidth}{!}{%
\begin{tabular}{lcccc}
\toprule
Method & nRF$_\mathrm{Rove}$\,$\downarrow$ & nAS\,$\downarrow$ & nRF\,$\downarrow$ & CID\,$\downarrow$ \\
\midrule
\rowcolor{oursbg} \textbf{Synapo} & \textbf{0.563} & \textbf{0.135} & \textbf{0.408} & \textbf{0.443} \\
\midrule
DINOv3 $\to$ FastME & 0.862 & 0.435 & 0.625 & 0.729 \\
CLIP $\to$ FastME & 0.793 & 0.285 & 0.575 & 0.573 \\
BioCLIP\,2 $\to$ FastME & 0.793 & 0.291 & 0.575 & 0.591 \\
PCA $\to$ CONTML & 0.862 & 0.348 & 0.625 & 0.656 \\
$k$-means chars. $\to$ IQ-TREE & 0.747 & 0.283 & 0.542 & 0.607 \\
VQ-VAE $\to$ IQ-TREE & 0.770 & 0.258 & 0.558 & 0.609 \\
DEPP-style $\to$ FastME & 0.655 & 0.152 & 0.475 & 0.474 \\
Hunt \& Pedersen $\to$ FastME & 0.862 & 0.390 & 0.625 & 0.676 \\
HComP-Net $\to$ FastME & 0.908 & 0.422 & 0.658 & 0.703 \\
Phylo-NN $\to$ NJ & 0.793 & 0.297 & 0.575 & 0.606 \\
\midrule
\multicolumn{5}{l}{\textit{Published results}} \\
\quad Hunt \& Pedersen~\cite{hunt2022rove} & 0.89 & 0.39\,$\pm$\,0.07 & -- & -- \\
\quad Phantom of the Elytra~\cite{phantom2025} & 0.86 & 0.33 & -- & -- \\
\midrule
\textit{Random tree} & 1.000 & 0.627 & 0.725 & 0.856 \\
\bottomrule
\end{tabular}
}
\end{minipage}\hfill
\begin{minipage}[t]{0.54\linewidth}
\centering
\caption{\textbf{Quartet error by task size.} Each column gives the number of species in an inference task. Results are aggregated within each dataset and task size.}
\label{tab:app_task_size}
\setlength{\tabcolsep}{2pt}
\resizebox{\linewidth}{!}{%
\begin{tabular}{lccccccccc}
\toprule
 & \multicolumn{3}{c}{Toy S0} & \multicolumn{3}{c}{Toy S1} & \multicolumn{3}{c}{Fish} \\
\cmidrule(lr){2-4}\cmidrule(lr){5-7}\cmidrule(l){8-10}
Method & 16 & 32 & 64 & 16 & 32 & 64 & 16 & 32 & 64 \\
\midrule
\rowcolor{oursbg} \textbf{Synapo} & \textbf{0.207} & \textbf{0.185} & \textbf{0.150} & \textbf{0.270} & \textbf{0.234} & \textbf{0.226} & \textbf{0.441} & \textbf{0.471} & \textbf{0.446} \\
\midrule
DINOv3 $\to$ FastME & 0.296 & 0.293 & 0.267 & 0.395 & 0.391 & 0.396 & 0.505 & 0.521 & 0.549 \\
CLIP $\to$ FastME & 0.295 & 0.305 & 0.251 & 0.391 & 0.391 & 0.384 & 0.506 & 0.521 & 0.554 \\
BioCLIP\,2 $\to$ FastME & 0.294 & 0.300 & 0.272 & 0.389 & 0.399 & 0.407 & 0.489 & 0.495 & 0.530 \\
PCA $\to$ CONTML & 0.416 & 0.383 & 0.379 & 0.449 & 0.412 & 0.405 & 0.526 & 0.541 & 0.554 \\
$k$-means chars. $\to$ IQ-TREE & 0.291 & 0.292 & 0.241 & 0.338 & 0.309 & 0.285 & 0.471 & 0.493 & 0.493 \\
VQ-VAE $\to$ IQ-TREE & 0.330 & 0.299 & 0.279 & 0.366 & 0.352 & 0.351 & 0.468 & 0.503 & 0.530 \\
DEPP-style $\to$ FastME & 0.304 & 0.301 & 0.268 & 0.318 & 0.322 & 0.300 & 0.468 & 0.494 & 0.531 \\
Hunt \& Pedersen $\to$ FastME & 0.353 & 0.354 & 0.369 & 0.424 & 0.436 & 0.431 & 0.517 & 0.550 & 0.518 \\
HComP-Net $\to$ FastME & 0.367 & 0.394 & 0.376 & 0.485 & 0.487 & 0.497 & 0.517 & 0.540 & 0.552 \\
Phylo-NN $\to$ NJ & 0.443 & 0.455 & 0.456 & 0.483 & 0.506 & 0.501 & 0.548 & 0.567 & 0.570 \\
\midrule
\textit{Generating characters (toy reference)} & 0.074 & 0.045 & 0.047 & 0.189 & 0.127 & 0.134 & -- & -- & -- \\
\bottomrule
\end{tabular}
}
\end{minipage}
\end{table}

\begin{table}[!htb]
\centering
\caption{\textbf{All baseline variants on Toy:} S0 (left) and S1 (right), with 126 tasks each. Entries are mean tree errors; lower is better. Each row specifies the representation and inference tool used.}
\label{tab:app_full_toy}
\footnotesize
\setlength{\tabcolsep}{3pt}
\begin{minipage}[t]{0.49\linewidth}\centering \resizebox{\linewidth}{!}{%
\begin{tabular}{lcccc}
\toprule
Method & Quartet\,$\downarrow$ & nRF\,$\downarrow$ & nAS\,$\downarrow$ & CID\,$\downarrow$ \\
\midrule
\rowcolor{oursbg} \textbf{Synapo} & \textbf{0.181} & \textbf{0.391} & \textbf{0.205} & \textbf{0.273} \\
\midrule
DINOv3 regions $\to$ NJ & 0.286 & 0.547 & 0.286 & 0.384 \\
DINOv3 regions $\to$ FastME & 0.285 & 0.540 & 0.283 & 0.381 \\
DINOv3 regions $\to$ UPGMA & 0.386 & 0.688 & 0.386 & 0.498 \\
DINOv3 image $\to$ NJ & 0.375 & 0.652 & 0.354 & 0.474 \\
DINOv3 foreground mean $\to$ NJ & 0.377 & 0.649 & 0.351 & 0.470 \\
CLIP regions $\to$ NJ & 0.288 & 0.553 & 0.291 & 0.383 \\
CLIP regions $\to$ FastME & 0.283 & 0.552 & 0.289 & 0.380 \\
CLIP regions $\to$ UPGMA & 0.472 & 0.783 & 0.473 & 0.599 \\
CLIP image $\to$ NJ & 0.502 & 0.853 & 0.509 & 0.641 \\
BioCLIP\,2 regions $\to$ NJ & 0.290 & 0.548 & 0.289 & 0.382 \\
BioCLIP\,2 regions $\to$ FastME & 0.289 & 0.538 & 0.284 & 0.377 \\
BioCLIP\,2 regions $\to$ UPGMA & 0.464 & 0.773 & 0.463 & 0.587 \\
BioCLIP\,2 image $\to$ NJ & 0.494 & 0.830 & 0.487 & 0.617 \\
PCA $\to$ CONTML & 0.393 & 0.781 & 0.441 & 0.548 \\
$k$-means characters $\to$ IQ-TREE & 0.275 & 0.563 & 0.297 & 0.384 \\
$k$-means characters $\to$ RAxML-NG & 0.277 & 0.566 & 0.298 & 0.387 \\
VQ-VAE characters $\to$ IQ-TREE & 0.303 & 0.578 & 0.307 & 0.407 \\
VQ-VAE characters $\to$ RAxML-NG & 0.302 & 0.575 & 0.304 & 0.404 \\
DEPP-style $\to$ NJ & 0.293 & 0.551 & 0.289 & 0.384 \\
DEPP-style $\to$ FastME & 0.291 & 0.545 & 0.285 & 0.381 \\
Hunt \& Pedersen $\to$ NJ & 0.352 & 0.614 & 0.330 & 0.443 \\
Hunt \& Pedersen $\to$ FastME & 0.359 & 0.616 & 0.333 & 0.446 \\
Hunt \& Pedersen $\to$ contml & 0.377 & 0.731 & 0.413 & 0.520 \\
HComP-Net prototypes $\to$ NJ & 0.389 & 0.642 & 0.350 & 0.473 \\
HComP-Net prototypes $\to$ FastME & 0.379 & 0.635 & 0.344 & 0.467 \\
HComP-Net backbone $\to$ NJ & 0.543 & 0.882 & 0.552 & 0.697 \\
HComP-Net backbone $\to$ FastME & 0.540 & 0.874 & 0.542 & 0.689 \\
Phylo-NN $\to$ NJ & 0.451 & 0.801 & 0.457 & 0.579 \\
Phylo-NN $\to$ FastME & 0.445 & 0.802 & 0.454 & 0.575 \\
\bottomrule
\end{tabular}
}\end{minipage}\hfill
\begin{minipage}[t]{0.49\linewidth}\centering \resizebox{\linewidth}{!}{%
\begin{tabular}{lcccc}
\toprule
Method & Quartet\,$\downarrow$ & nRF\,$\downarrow$ & nAS\,$\downarrow$ & CID\,$\downarrow$ \\
\midrule
\rowcolor{oursbg} \textbf{Synapo} & \textbf{0.243} & \textbf{0.484} & \textbf{0.251} & \textbf{0.333} \\
\midrule
DINOv3 regions $\to$ NJ & 0.394 & 0.656 & 0.361 & 0.485 \\
DINOv3 regions $\to$ FastME & 0.394 & 0.651 & 0.360 & 0.487 \\
DINOv3 regions $\to$ UPGMA & 0.448 & 0.752 & 0.441 & 0.562 \\
DINOv3 image $\to$ NJ & 0.446 & 0.728 & 0.418 & 0.553 \\
DINOv3 foreground mean $\to$ NJ & 0.441 & 0.728 & 0.416 & 0.549 \\
CLIP regions $\to$ NJ & 0.399 & 0.656 & 0.359 & 0.481 \\
CLIP regions $\to$ FastME & 0.389 & 0.653 & 0.359 & 0.477 \\
CLIP regions $\to$ UPGMA & 0.512 & 0.824 & 0.511 & 0.648 \\
CLIP image $\to$ NJ & 0.534 & 0.882 & 0.539 & 0.677 \\
BioCLIP\,2 regions $\to$ NJ & 0.395 & 0.653 & 0.361 & 0.481 \\
BioCLIP\,2 regions $\to$ FastME & 0.399 & 0.655 & 0.362 & 0.484 \\
BioCLIP\,2 regions $\to$ UPGMA & 0.510 & 0.816 & 0.504 & 0.639 \\
BioCLIP\,2 image $\to$ NJ & 0.515 & 0.870 & 0.522 & 0.656 \\
PCA $\to$ CONTML & 0.422 & 0.808 & 0.463 & 0.577 \\
$k$-means characters $\to$ IQ-TREE & 0.311 & 0.621 & 0.325 & 0.426 \\
$k$-means characters $\to$ RAxML-NG & 0.310 & 0.623 & 0.328 & 0.427 \\
VQ-VAE characters $\to$ IQ-TREE & 0.357 & 0.643 & 0.350 & 0.462 \\
VQ-VAE characters $\to$ RAxML-NG & 0.356 & 0.643 & 0.349 & 0.462 \\
DEPP-style $\to$ NJ & 0.319 & 0.598 & 0.314 & 0.416 \\
DEPP-style $\to$ FastME & 0.313 & 0.587 & 0.311 & 0.410 \\
Hunt \& Pedersen $\to$ NJ & 0.432 & 0.719 & 0.403 & 0.528 \\
Hunt \& Pedersen $\to$ FastME & 0.430 & 0.713 & 0.401 & 0.527 \\
Hunt \& Pedersen $\to$ contml & 0.428 & 0.784 & 0.453 & 0.570 \\
HComP-Net prototypes $\to$ NJ & 0.486 & 0.776 & 0.455 & 0.591 \\
HComP-Net prototypes $\to$ FastME & 0.490 & 0.777 & 0.457 & 0.595 \\
HComP-Net backbone $\to$ NJ & 0.562 & 0.910 & 0.578 & 0.725 \\
HComP-Net backbone $\to$ FastME & 0.558 & 0.889 & 0.559 & 0.710 \\
Phylo-NN $\to$ NJ & 0.497 & 0.843 & 0.495 & 0.625 \\
Phylo-NN $\to$ FastME & 0.498 & 0.843 & 0.497 & 0.629 \\
\bottomrule
\end{tabular}
}\end{minipage}
\end{table}

\begin{table}[!htb]
\centering
\caption{\textbf{All baseline variants on Fish} (left, 105 tasks) and \textbf{Rove-Tree-11} (right, mean over three splits and three seeds). Lower values are better for the four tree distances; higher genus recovery is better. Rove-Tree-11 has one inferred tree per split and seed.}
\label{tab:app_full_real}
\footnotesize
\setlength{\tabcolsep}{3pt}
\begin{minipage}[t]{0.49\linewidth}\centering \resizebox{\linewidth}{!}{%
\begin{tabular}{lccccc}
\toprule
Method & Quartet\,$\downarrow$ & nRF\,$\downarrow$ & nAS\,$\downarrow$ & CID\,$\downarrow$ & Genus\,$\uparrow$ \\
\midrule
\rowcolor{oursbg} \textbf{Synapo} & \textbf{0.450} & \textbf{0.831} & \textbf{0.470} & \textbf{0.599} & \textbf{0.389} \\
\midrule
DINOv3 regions $\to$ NJ & 0.512 & 0.894 & 0.525 & 0.669 & 0.249 \\
DINOv3 regions $\to$ FastME & 0.513 & 0.889 & 0.525 & 0.670 & 0.264 \\
DINOv3 regions $\to$ UPGMA & 0.527 & 0.902 & 0.546 & 0.681 & 0.231 \\
DINOv3 image $\to$ NJ & 0.489 & 0.867 & 0.508 & 0.644 & 0.316 \\
DINOv3 foreground mean $\to$ NJ & 0.560 & 0.931 & 0.567 & 0.719 & 0.167 \\
CLIP regions $\to$ NJ & 0.515 & 0.886 & 0.526 & 0.667 & 0.249 \\
CLIP regions $\to$ FastME & 0.514 & 0.884 & 0.522 & 0.663 & 0.255 \\
CLIP regions $\to$ UPGMA & 0.561 & 0.924 & 0.580 & 0.722 & 0.140 \\
CLIP image $\to$ NJ & 0.558 & 0.921 & 0.563 & 0.710 & 0.161 \\
BioCLIP\,2 regions $\to$ NJ & 0.492 & 0.864 & 0.504 & 0.642 & 0.322 \\
BioCLIP\,2 regions $\to$ FastME & 0.494 & 0.862 & 0.503 & 0.643 & 0.328 \\
BioCLIP\,2 regions $\to$ UPGMA & 0.533 & 0.898 & 0.550 & 0.688 & 0.225 \\
BioCLIP\,2 image $\to$ NJ & 0.501 & 0.874 & 0.511 & 0.651 & 0.298 \\
PCA $\to$ CONTML & 0.533 & 0.916 & 0.547 & 0.692 & 0.188 \\
$k$-means characters $\to$ IQ-TREE & 0.479 & 0.870 & 0.505 & 0.636 & 0.304 \\
$k$-means characters $\to$ RAxML-NG & 0.480 & 0.870 & 0.504 & 0.637 & 0.301 \\
VQ-VAE characters $\to$ IQ-TREE & 0.484 & 0.869 & 0.504 & 0.639 & 0.310 \\
VQ-VAE characters $\to$ RAxML-NG & 0.484 & 0.869 & 0.505 & 0.640 & 0.301 \\
DEPP-style $\to$ NJ & 0.481 & 0.862 & 0.492 & 0.626 & 0.340 \\
DEPP-style $\to$ FastME & 0.481 & 0.864 & 0.498 & 0.630 & 0.334 \\
Hunt \& Pedersen $\to$ NJ & 0.532 & 0.903 & 0.542 & 0.683 & 0.219 \\
Hunt \& Pedersen $\to$ FastME & 0.527 & 0.908 & 0.543 & 0.683 & 0.207 \\
Hunt \& Pedersen $\to$ contml & 0.556 & 0.930 & 0.569 & 0.717 & 0.170 \\
HComP-Net prototypes $\to$ NJ & 0.532 & 0.930 & 0.555 & 0.697 & 0.143 \\
HComP-Net prototypes $\to$ FastME & 0.526 & 0.922 & 0.551 & 0.693 & 0.161 \\
HComP-Net backbone $\to$ NJ & 0.546 & 0.917 & 0.557 & 0.707 & 0.158 \\
HComP-Net backbone $\to$ FastME & 0.549 & 0.923 & 0.560 & 0.711 & 0.161 \\
Phylo-NN $\to$ NJ & 0.555 & 0.934 & 0.566 & 0.711 & 0.125 \\
Phylo-NN $\to$ FastME & 0.560 & 0.940 & 0.572 & 0.718 & 0.106 \\
\bottomrule
\end{tabular}
}\end{minipage}\hfill
\begin{minipage}[t]{0.49\linewidth}\centering \resizebox{\linewidth}{!}{%
\begin{tabular}{lccccc}
\toprule
Method & Quartet\,$\downarrow$ & nRF\,$\downarrow$ & nAS\,$\downarrow$ & CID\,$\downarrow$ & Genus\,$\uparrow$ \\
\midrule
\rowcolor{oursbg} \textbf{Synapo} & \textbf{0.270} & \textbf{0.491} & \textbf{0.216} & 0.595 & \textbf{0.655} \\
\midrule
DINOv3 regions $\to$ NJ & 0.444 & 0.572 & 0.367 & 0.718 & 0.500 \\
DINOv3 regions $\to$ FastME & 0.504 & 0.567 & 0.367 & 0.740 & 0.571 \\
DINOv3 regions $\to$ UPGMA & 0.422 & 0.585 & 0.345 & 0.674 & 0.464 \\
DINOv3 image $\to$ NJ & 0.357 & 0.577 & 0.297 & 0.653 & 0.500 \\
DINOv3 foreground mean $\to$ NJ & 0.509 & 0.601 & 0.420 & 0.781 & 0.357 \\
CLIP regions $\to$ NJ & 0.378 & 0.557 & 0.302 & 0.640 & 0.464 \\
CLIP regions $\to$ FastME & 0.350 & 0.555 & 0.298 & 0.646 & 0.500 \\
CLIP regions $\to$ UPGMA & 0.372 & 0.594 & 0.305 & 0.650 & 0.464 \\
CLIP image $\to$ NJ & 0.371 & 0.592 & 0.349 & 0.686 & 0.321 \\
BioCLIP\,2 regions $\to$ NJ & 0.357 & 0.550 & 0.297 & 0.630 & 0.571 \\
BioCLIP\,2 regions $\to$ FastME & 0.365 & 0.558 & 0.288 & 0.642 & 0.571 \\
BioCLIP\,2 regions $\to$ UPGMA & 0.365 & 0.585 & 0.308 & 0.652 & 0.464 \\
BioCLIP\,2 image $\to$ NJ & 0.385 & 0.582 & 0.347 & 0.679 & 0.429 \\
PCA $\to$ CONTML & 0.462 & 0.598 & 0.400 & 0.727 & 0.357 \\
$k$-means characters $\to$ IQ-TREE & 0.400 & 0.549 & 0.307 & 0.670 & 0.512 \\
$k$-means characters $\to$ RAxML-NG & 0.404 & 0.549 & 0.312 & 0.672 & 0.512 \\
VQ-VAE characters $\to$ IQ-TREE & 0.408 & 0.555 & 0.298 & 0.682 & 0.500 \\
VQ-VAE characters $\to$ RAxML-NG & 0.393 & 0.558 & 0.299 & 0.677 & 0.488 \\
DEPP-style $\to$ NJ & 0.292 & 0.513 & 0.243 & \textbf{0.585} & 0.548 \\
DEPP-style $\to$ FastME & 0.290 & 0.511 & 0.244 & 0.591 & 0.571 \\
Hunt \& Pedersen $\to$ NJ & 0.502 & 0.607 & 0.459 & 0.754 & 0.274 \\
Hunt \& Pedersen $\to$ FastME & 0.502 & 0.602 & 0.451 & 0.749 & 0.286 \\
Hunt \& Pedersen $\to$ contml & 0.525 & 0.635 & 0.501 & 0.790 & 0.167 \\
HComP-Net prototypes $\to$ NJ & 0.477 & 0.596 & 0.378 & 0.715 & 0.393 \\
HComP-Net prototypes $\to$ FastME & 0.475 & 0.600 & 0.389 & 0.724 & 0.405 \\
HComP-Net backbone $\to$ NJ & 0.465 & 0.602 & 0.414 & 0.718 & 0.238 \\
HComP-Net backbone $\to$ FastME & 0.469 & 0.623 & 0.424 & 0.732 & 0.179 \\
Phylo-NN $\to$ NJ & 0.428 & 0.577 & 0.350 & 0.686 & 0.369 \\
Phylo-NN $\to$ FastME & 0.437 & 0.579 & 0.364 & 0.699 & 0.357 \\
\bottomrule
\end{tabular}
}\end{minipage}
\end{table}

\begin{table}[!htb]
\centering
\caption{\textbf{Rove-Tree-11 results by held-out subfamily.} Each split is averaged over three seeds. Scores show disagreement with the corresponding reference subtree.}
\label{tab:app_rove_splits}
\footnotesize
\setlength{\tabcolsep}{3pt}
\begin{tabular}{lcccccccccccc}
\toprule
 & \multicolumn{4}{c}{test Xantholininae (standard)} & \multicolumn{4}{c}{test Staphylininae} & \multicolumn{4}{c}{test Paederinae} \\
\cmidrule(lr){2-5}\cmidrule(lr){6-9}\cmidrule(l){10-13}
Method & Quartet & nRF & nAS & CID & Quartet & nRF & nAS & CID & Quartet & nRF & nAS & CID \\
\midrule
\rowcolor{oursbg} \textbf{Synapo} & 0.197 & 0.408 & 0.135 & 0.443 & 0.282 & 0.547 & 0.262 & 0.782 & 0.331 & 0.516 & 0.253 & 0.560 \\
\midrule
DINOv3 $\to$ FastME & 0.543 & 0.625 & 0.435 & 0.729 & 0.500 & 0.552 & 0.374 & 0.838 & 0.468 & 0.524 & 0.292 & 0.652 \\
CLIP $\to$ FastME & 0.320 & 0.575 & 0.285 & 0.573 & 0.341 & 0.566 & 0.326 & 0.784 & 0.391 & 0.524 & 0.282 & 0.580 \\
BioCLIP\,2 $\to$ FastME & 0.360 & 0.575 & 0.291 & 0.591 & 0.362 & 0.552 & 0.325 & 0.773 & 0.372 & 0.548 & 0.246 & 0.562 \\
PCA $\to$ CONTML & 0.438 & 0.625 & 0.348 & 0.656 & 0.500 & 0.573 & 0.495 & 0.869 & 0.447 & 0.595 & 0.357 & 0.657 \\
$k$-means chars. $\to$ IQ-TREE & 0.424 & 0.542 & 0.283 & 0.607 & 0.392 & 0.559 & 0.359 & 0.819 & 0.384 & 0.548 & 0.280 & 0.585 \\
VQ-VAE $\to$ IQ-TREE & 0.405 & 0.558 & 0.258 & 0.609 & 0.394 & 0.559 & 0.353 & 0.821 & 0.425 & 0.548 & 0.282 & 0.616 \\
DEPP-style $\to$ FastME & 0.216 & 0.475 & 0.152 & 0.474 & 0.393 & 0.559 & 0.361 & 0.820 & 0.262 & 0.500 & 0.218 & 0.478 \\
Hunt \& Pedersen $\to$ FastME & 0.473 & 0.625 & 0.390 & 0.676 & 0.576 & 0.587 & 0.613 & 0.910 & 0.458 & 0.595 & 0.351 & 0.661 \\
HComP-Net $\to$ FastME & 0.480 & 0.658 & 0.422 & 0.703 & 0.538 & 0.564 & 0.452 & 0.862 & 0.406 & 0.579 & 0.293 & 0.608 \\
Phylo-NN $\to$ NJ & 0.381 & 0.575 & 0.297 & 0.606 & 0.510 & 0.575 & 0.454 & 0.845 & 0.394 & 0.579 & 0.300 & 0.606 \\
\bottomrule
\end{tabular}

\end{table}
\end{document}